\documentclass{article} 
\usepackage{iclr2027_conference,times}

\usepackage{amsmath,amsfonts,bm}

\def\eqref#1{equation~\ref{#1}}

\def\1{\bm{1}}

\DeclareMathAlphabet{\mathsfit}{\encodingdefault}{\sfdefault}{m}{sl}
\SetMathAlphabet{\mathsfit}{bold}{\encodingdefault}{\sfdefault}{bx}{n}

\usepackage{rotating}
\usepackage{hyperref}
\usepackage{url}
\usepackage{xcolor}
\usepackage{amsmath,amssymb}
\usepackage{graphicx}
\usepackage{booktabs}
\usepackage{float}
\usepackage{algorithm}
\usepackage{algpseudocode}
\usepackage{wrapfig}
\usepackage[table]{xcolor}
\usepackage{booktabs}
\usepackage{multirow}
\usepackage{subcaption}
\usepackage{placeins}
\definecolor{splgray}{RGB}{105,105,105}

\title{VGN: Value-Guided Navigation from RGB for Robot Motion Planning}

\vspace{-1em}
\author{
Md. Al-Masrur Khan, Mahmoud Ali and Lantao Liu \\
\small Luddy School of Informatics, Computing, and Engineering, Indiana University, Bloomington, IN, USA \\
\texttt{\{khanmdal, alimaa, lantao\}@iu.edu}
}

\iclrfinalcopy 
\definecolor{vgnteal}{HTML}{0F766E}
\definecolor{vgnblue}{HTML}{005A9C}

\hypersetup{
    colorlinks=true,
    citecolor=vgnteal,
    linkcolor=vgnblue,
    urlcolor=vgnteal
}

\newcommand{\vgnref}[2]{\hyperref[#2]{#1~\ref*{#2}}}
\begin{document}

\maketitle
\vspace{-2em}
\begin{abstract}
\vspace{-1em}
Visual navigation from monocular RGB observations remains challenging due to the need for reliable scene understanding and safe decision-making in diverse real-world environments. Existing modular approaches often depend on additional sensing or interaction-heavy pipelines for reliable traversability estimation, while end-to-end methods typically infer navigation-relevant structure indirectly through trajectory-centric supervision. Motivated by
these observations, we propose Value-Guided Navigation (VGN)\footnote{ \url{https://masrur02.github.io/VGN-ProjectPage/}.}, an RGB-based framework for learning dense traversability-aware and goal-conditioned planning representations for downstream navigation. To achieve this, we leverage vision foundation models together with classical
planning algorithms to generate dense traversability and cost-to-go pseudo-labels directly from static RGB images. This supervision is generated without trajectory supervision or robot interaction and is used to train the student planning representation model. The learned representation is planner-agnostic and can be integrated with multiple downstream planning mechanisms. Experiments across multiple outdoor datasets, closed-loop simulation environments, and real-world deployment on a Unitree Go2 robot demonstrate effective RGB-based traversability
estimation and local motion planning.

\end{abstract}
\vspace{-2em}
\section{Introduction}
\vspace{-1em}
Recently, visual navigation has emerged as a fundamental problem in robotics, attracting growing interest from both the robotics and computer vision communities~\citep{shah2023vint,wortsman2019learning}. By relying primarily on visual observations for environment understanding,
visual navigation can reduce dependence on additional sensing for
perception and local planning. However, robust operation in diverse
real-world environments still requires reliable scene understanding and
safe decision-making. Existing visual navigation systems generally follow either modular or end-to-end paradigms~\citep{pushp2025navigating}. Modular approaches typically adopt a sense-plan-act pipeline. These systems first estimate the environment's traversability or semantic representations, and subsequently generate trajectories using classical optimization-based or sampling-based planners~\citep{wellhausen2021rough, cao2022autonomous}. Such approaches are often interpretable and can generalize well across environments. However, learning reliable traversability representations often depends on large-scale robot interaction, temporal aggregation, or additional sensing and state estimation pipelines in diverse real-world environments~\citep{gasparino2022wayfast,frey2024roadrunner,jung2024v}. Moreover, explicit map construction and planning stages may introduce additional computational overhead and latency~\citep{roth2310viplanner}.
In contrast to modular pipelines, recent learning-based navigation methods directly predict navigation actions, waypoints, or trajectories from visual observations, enabling adaptive and reactive navigation behaviors~\citep{ramesh2026enavi, cai2505navdp}. Existing approaches are commonly trained through imitation learning (IL), reinforcement learning (RL), or optimization-based learning paradigms such as imperative learning (ImpL)~\citep{shah2023gnm,kulkarni2024reinforcement,yang2023iplanner}. IL-based methods learn navigation behaviors from expert demonstrations, requiring navigation-relevant scene understanding to be inferred indirectly from demonstrated navigation behavior, which can limit generalization when demonstration diversity is limited~\citep{sridhar2024nomad, inglin2026less}. RL-based approaches alleviate the need for expert demonstrations, but often require large-scale simulation environments, carefully designed reward functions, and extensive interaction data for stable training~\citep{truong2023rethinking, wang2026collisionawareobjectgoalvisualnavigation}. More recent optimization-driven approaches based on ImpL improve trajectory prediction through differentiable planning objectives and geometric cost functions~\citep{yang2023iplanner, roth2310viplanner}, allowing models to infer navigation-relevant environmental structure more explicitly compared to direct policy learning. However, these methods still rely on sequential navigation data and trajectory-based supervision, which requires costly trajectory collection and learns planning-oriented representations indirectly from demonstrated behaviors or optimization trajectories.

In light of these observations, we ask: \textit{Can navigation-oriented planning structure be learned explicitly without relying on trajectory-centric supervision, while still retaining the reactive behavior of learned navigation systems and the structured reasoning of modular planners?} We posit that goal-conditioned cost-to-go representations provide a principled middle ground between these two paradigms. To this end, we propose Value-Guided Navigation (VGN) that learns traversability-aware and goal-conditioned cost-to-go representations directly from RGB observations. Rather than directly predicting navigation actions or trajectories, VGN explicitly models traversability-aware and goal-conditioned planning representations for downstream path generation. To achieve this, we introduce a scalable \emph{supervision-generation pipeline} that combines vision foundation models with classical planning to transform static RGB imagery into dense traversability and goal-conditioned cost-to-go pseudo-labels directly in image space. In this way, abundant static visual data is converted into navigation-oriented supervision without expert demonstrations, robot interaction, or sequential navigation data, aligning with recent calls to transform large-scale world data into robot-usable supervision~\citep{karcini2026robots}. The resulting pseudo-labels are used to train the student model to predict planning representations directly from RGB observations. The student model uses a lightweight region-level \textit{semantic distillation module} to align region representations derived from dense encoder features with text-grounded teacher embeddings, encouraging terrain-aware semantic structure in the learned representation. The distilled features then pass through a \textit{traversability head} and a goal-conditioned \textit{cost-to-go head} to predict dense traversability and planning representations. 
The student thus avoids repeated traversability estimation using the computationally expensive vision foundation model-based teacher, while amortizing goal-conditioned cost-to-go computation into a learned prediction. During inference, a lightweight planner uses the representations predicted from a single RGB observation and a projected image-space goal to generate navigation paths in image space. A lightweight controller then converts these waypoints into linear and angular velocity commands. Extensive experiments and real-world deployment on a Unitree Go2 robot demonstrate robust RGB-based traversability estimation and cost-to-go-guided local planning during closed-loop navigation.




\vspace{-1em}
\section{Related Work}
\vspace{-1em}
\subsection{Modular Visual Navigation}
\vspace{-1em}
Most modular visual navigation systems estimate traversability or navigability representations from visual observations and subsequently use downstream planners for trajectory generation. Early modular approaches relied on geometric and semantic terrain representations to construct traversability maps~\citep{meng2023terrainnet,frey2024roadrunner,chen2024learning}. TerrainNet~\citep{meng2023terrainnet} and RoadRunner~\citep{frey2024roadrunner} jointly modeled semantic and geometric terrain understanding for off-road navigation, while ALTER~\citep{chen2024learning} leveraged LiDAR-derived geometric costs to supervise online visual traversability learning. Although these approaches improve navigation safety in unstructured environments, they often rely on annotated terrain labels or manually designed costs. To reduce manual annotations, another line of work explored traversability learning from robot interactions and traversal experience~\citep{gasparino2022wayfast,sathyamoorthyterrapn,gasparino2024wayfaster,castro2023does}. TerraPN~\citep{sathyamoorthyterrapn} predicted dense traversability cost maps from RGB observations and robot motion signals, while WayFAST~\citep{gasparino2022wayfast} focused on self-supervised traversable path prediction from robot experience. WayFASTER~\citep{gasparino2024wayfaster} further modeled traction-aware terrain understanding for off-road navigation. However, supervision is often limited to traversed trajectories, leading to sparse learning signals and limited generalization. 

More recent approaches increasingly leverage vision foundation models (VFMs) for traversability estimation and navigation~\citep{mattamala2025wild,frey2023fast,jung2024v,wang2025genie,schreiber2025you,potnis2026catnav}. Methods such as Wild Visual Navigation~\citep{mattamala2025wild}, V-STRONG~\citep{jung2024v}, and Genie~\citep{wang2025genie} leverage DINO- and SAM-based~\citep{oquab2023dinov2,ravi2025sam} priors for traversability and terrain understanding. Chungus~\citep{schreiber2025you} additionally combines DINOv2 features with LiftUp-based upsampled visual representations~\citep{suri2024lift} for navigation-aware terrain reasoning. Approaches such as CatNav~\citep{potnis2026catnav} and TRAIL~\citep{jia2026off} move beyond standard traversability estimation toward planning-oriented navigation representations, where CatNav leverages VLM-based cost-aware navigation, while TRAIL additionally uses LiDAR to learn implicit neural traversability representations for trajectory optimization. A related line of work explores planning directly in image space, from graph-based path search over image-derived costs~\citep{4399343} to depth-aware pixel-space A* planning~\citep{Aich-2025-149738}. POVNav~\citep{pushp2025navigating} further explores navigability-guided subgoal selection and visual path planning. Our approach instead learns traversability-aware and goal-conditioned cost-to-go representations directly from single RGB observations without robot trajectory supervision, enabling image-space path planning through different downstream planners.

\vspace{-1em}
\subsection{End-to-End Visual Navigation}
\vspace{-1em}
End-to-end visual navigation methods aim to directly predict navigation actions, trajectories, or waypoints from onboard observations without relying on explicit mapping or multi-stage planning pipelines. One prominent direction is imitation learning, where navigation policies are learned from expert demonstrations~\citep{bojarski2016end,pfeiffer2017perception,bansal2018chauffeurnet, inglin2026less}. While such approaches can learn effective navigation behaviors, they often generalize poorly to unfamiliar environments and are limited by the quality and diversity of demonstrations. Recent methods such as LIMO~\citep{inglin2026less} attempt to address these limitations by combining expert demonstrations with geometric planner-generated trajectories for scalable supervision. Another major direction explores RL for end-to-end navigation through interaction-based learning~\citep{zhang2016learning,stachowicz2023fastrlap, xi2026cerlp,huang2026tnavrl,seneviratne2025halo}. RL enables navigation policies to be learned directly through interaction and simulation-based training, reducing dependence on demonstrations. However, low sampling efficiency and sparse rewards often make RL-based navigation computationally expensive, particularly for high-dimensional observations.

To address some limitations of imitation and reinforcement learning, iPlanner~\citep{yang2023iplanner} introduced imperative learning via bilevel optimization over differentiable planning objectives without explicit trajectory demonstrations, while ViPlanner~\citep{roth2310viplanner} further extended this line of work with semantic-aware trajectory prediction. Recent advances increasingly explore transformer-, diffusion-, and generative-flow-based models for action and trajectory generation~\citep{cai2505navdp,zeng2025navidiffusor,sridhar2024nomad,gode2024flownav,ren2025prior}. NaviDiffusor~\citep{zeng2025navidiffusor} investigates how to bridge classical cost-based planning and end-to-end learning through diffusion-guided path generation. Beyond point-goal navigation, NoMaD~\citep{sridhar2024nomad} and FlowNav~\citep{gode2024flownav} extend these frameworks toward goal-image-conditioned navigation, while recent methods further explore language-conditioned embodied navigation and action generation~\citep{zhang2025ventura,hirose2024lelan,cheng2024navila,kim2024openvla,hirose2025omnivla}. Unlike goal-image-conditioned and vision-language approaches, our method focuses on RGB-based perception and local planning for point-goal navigation.
\vspace{-.7em}
\section{Methodology}
\vspace{-1em}
This section presents our VGN framework for learning traversability-aware and goal-conditioned planning representations directly from monocular RGB observations. We first formulate the overall navigation problem and provide an overview of the proposed framework. Next, we describe the teacher-driven supervision generation process and the proposed planning representation learning framework. Finally, we describe downstream navigation using the learned representation.

\vspace{-1em}
\subsection{Overview}
\vspace{-1em}
Given a monocular RGB observation
\(I_t \in \mathbb{R}^{H \times W \times 3}\) and an image-space goal \(\bar{g}_t\), the objective is to predict a dense traversability map \(T_t \in \mathbb{R}^{H \times W}\) and a goal-conditioned cost-to-go representation \(V_t \in \mathbb{R}^{H \times W}\) for local image-space planning. 
During deployment, the image-space goal $\bar{g}_t$ is obtained by transforming a global 3D point goal $g_t$ into the robot's local frame using its pose from an external localization system, followed by a ground-plane projection using camera parameters. Goals outside the camera view are mapped to bounded image-space targets based on their relative direction, with detailed projection and target-selection rules provided in \vgnref{Appendix}{gpn}.
\begin{figure}[h]
    \centering
    \includegraphics[width=1.0\textwidth]{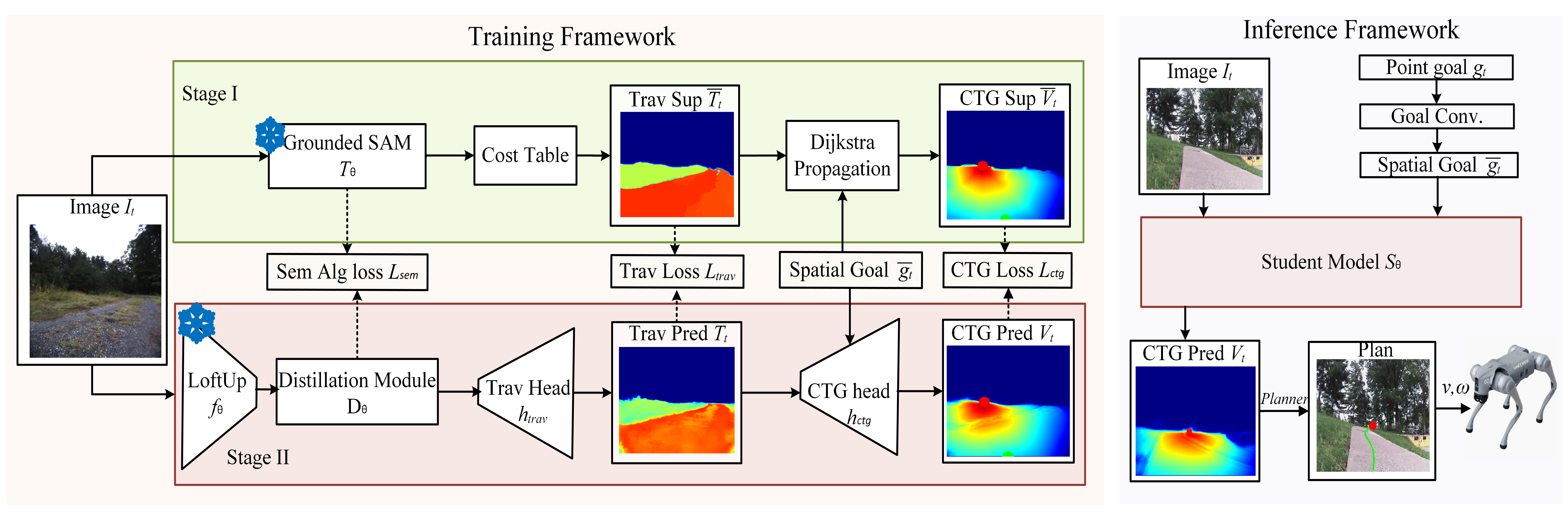}
    \vspace{-1.5em}
    \caption{Overview of the proposed framework.}
    \vspace{-2em}
    \label{m}
\end{figure}
 A downstream planner \(\mathcal{P}\) uses \(V_t\) built on top of \(T_t\) and the spatial goal to generate an image-space path \(s_{1:N}\) of \(N\) waypoints, where \(s_i=[u_i,v_i]\) denotes the pixel location of the \(i\)-th waypoint. To learn these representations, we formulate goal-conditioned cost-to-go prediction as a pseudo-supervised representation learning problem, as illustrated in \vgnref{Figure}{m}. During training, a teacher model  \(T_{\phi}\) first

 generates dense traversability and goal-conditioned cost-to-go pseudo-labels \((\bar{T}_t,\bar{V}_t)\) from the RGB observation \(I_t\) and a sampled image-space goal \(\bar{g}_t\) (\vgnref{\S}{t}). A student model \(S_{\theta}\), consisting of a frozen LoftUp encoder \(f_{\theta}\)~\citep{huang2025loftup}, a semantic distillation module \(D_{\theta}\), and lightweight prediction heads \(h_{trav}\) and \(h_{ctg}\), then learns the dense traversability map \(T_t\) and cost-to-go representation \(V_t\) by aligning region-level visual features with teacher region embeddings (\vgnref{\S}{s}). During inference, the student predicts \(T_t\) from the RGB observation and \(V_t\) conditioned on the projected image-space goal \(\bar{g}_t\). These representations are subsequently used by the planner \(\mathcal{P}\) for local path generation , followed by a lightweight
controller for closed-loop navigation (\vgnref{\S}{n}).

\vspace{-1em}
\subsection{Teacher-Driven Supervision Generation}
\label{t}

Given an RGB observation \(I_t\) and a predefined set of terrain classes \(\mathcal{C}=\{c_k\}_{k=1}^{K}\), our teacher model \(T_{\phi}\), based on GroundedSAM~\citep{ren2024grounded}, extracts a set of text-grounded semantic regions \(\mathcal{R}_t=\{(m_k,f_k,c_k)\}_{k=1}^{K}\), where \(m_k\), \(f_k\), and \(c_k\) denote the binary region mask, semantic region feature, and associated terrain category, of the \(k\)-th region, respectively. Specifically, GroundingDINO~\citep{liu2024grounding} first predicts text-conditioned region proposals, which are subsequently refined into dense object masks using SAM~\citep{Kirillov_2023_ICCV}. Each terrain category (i.e., road, grass, tree) is then assigned a traversability prior range \(t_k \in [0,1]\), where highly traversable regions are assigned higher traversability values while visually challenging terrain regions receive lower values. The traversability value of each region is estimated using the confidence score of the grounded prediction within its assigned traversability range. Since multiple text-grounded regions may spatially overlap, the dense traversability pseudo-label \(\bar{T}_t\) is generated by averaging the traversability values over overlapping regions.

In the next stage, the resulting traversability field is used to construct goal-conditioned planning representations. We randomly sample image-space goals \(\bar{g}_t\) from traversable regions and generate a dense cost-to-go pseudo-label \(\bar{V}_t\) using Dijkstra-based~\citep{dijkstra1959note} cost-to-go propagation over the traversability field. Unlike trajectory-centric supervision that provides only sparse path-level guidance, the resulting dense cost-to-go representation enables the student model to learn the global planning structure of the environment across the entire image space. The propagation cost is defined as $\psi(i,j)=\alpha d(i,j)+\beta(1-\bar{T}_t(j))^2$, where $d(i,j)$ denotes the spatial transition cost between neighboring pixels and $(1-\bar{T}_t(j))^2$ penalizes propagation through low-traversability regions. In practice, $d(i,j)$ corresponds to the Euclidean step distance between neighboring pixels in the 8-connected image graph, encouraging spatially smooth propagation while biasing planning toward safer and more traversable regions. Together, the generated pseudo-labels \((\bar{T}_t,\bar{V}_t)\) provide the planning supervision for training the student network.

\subsection{Planning Representation Learning}
\label{s}
\vspace{-0.5em}
Given the RGB observation \(I_t\), the student model \(S_{\theta}\) first extracts dense visual features using a frozen LoftUp encoder \(f_{\theta}\), producing a high-resolution feature map \(F_{raw}\in\mathbb{R}^{C\times H\times W}\). These features are then projected through a lightweight residual projection block of the semantic distillation module \(D_{\theta}\) (\vgnref{Figure}{distill}) to obtain projected features \(F_{proj}\in\mathbb{R}^{C_p\times H\times W}\). From \(F_{proj}\), we construct student region tokens \(q_k\in\mathbb{R}^{C_p}\) through masked average pooling using the semantic masks \(m_k\) from the teacher model. We also construct the corresponding teacher semantic tokens \(t_k\in\mathbb{R}^{C_p}\) from the grounded semantic embeddings \(f_k\) extracted by GroundingDINO, providing semantically grounded representations of the same physical regions. We then align the student region tokens with the corresponding teacher semantic tokens through lightweight cross-attention,
\(
\hat{q}_k=\mathrm{Attn}(q_k,t_k,t_k)
\),
where the student tokens act as queries, and the teacher semantic tokens serve as keys and values in
\(
\mathrm{Attn}(Q,K,V)=\mathrm{softmax}(QK^\top)V
\),
encouraging the student features to progressively reorganize the frozen visual representations toward semantically grounded terrain-aware structure. The refined semantic tokens are then injected back into the \(F_{proj}\) to produce a grounded representation \(F_{ground}\). 
\begin{wrapfigure}{r}{0.5\textwidth}
\centering
\includegraphics[width=0.5\textwidth]{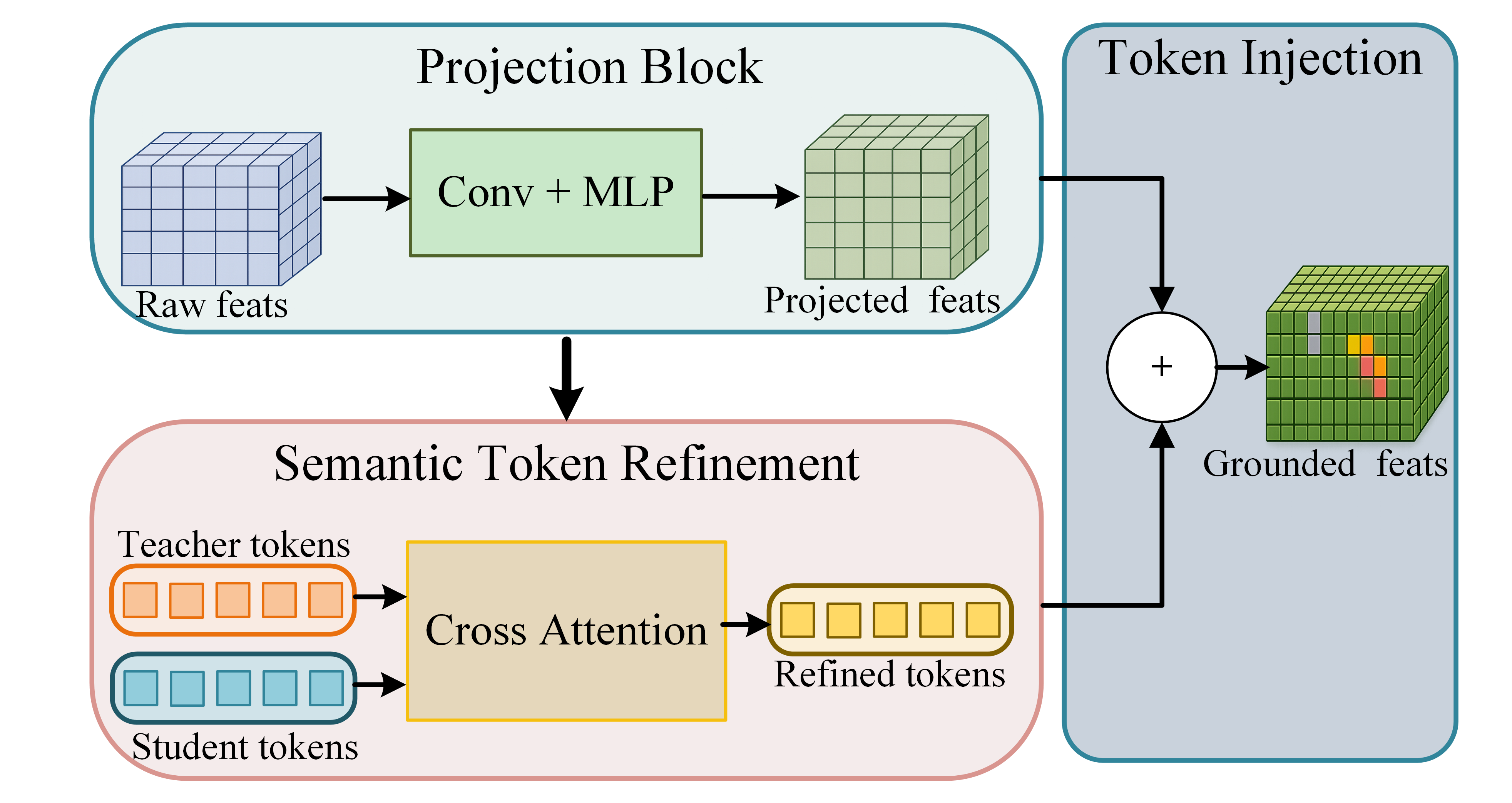}
\vspace{-8mm}
\caption{Semantic distillation module.}
\label{distill}
\vspace{-1.5em}
\end{wrapfigure}
During training, we optimize the semantic distillation module $D_{\theta}$ using a region-level semantic alignment loss between the pooled grounded student features $\bar{f}_{k}$ from $F_{\mathrm{ground}}$ and the corresponding teacher embeddings $f_k$:
\(
L_{\mathrm{sem}} = 1-\frac{f_k \cdot \bar{f}_k}{\|f_k\|\|\bar{f}_k\|}.
\)
Through backpropagation, the projected representation $F_{\mathrm{proj}}$ gradually acquires the distilled semantic grounding from the teacher-guided refinement process, as qualitatively illustrated by the t-SNE visualizations in \vgnref{Appendix Figure}{fig:tsne}. In parallel, the traversability and cost-to-go losses ($L_{\mathrm{trav}}$ and $L_{\mathrm{ctg}}$) directly supervise the prediction pathway originating from $F_{\mathrm{proj}}$. Together, these objectives encourage $F_{\mathrm{proj}}$ to learn both semantically grounded and task-relevant representations, enabling inference without teacher inputs.

The projected representation $F_{\mathrm{proj}}$ is used during both training and inference to predict a dense traversability map $T_t\in\mathbb{R}^{H\times W}$ through a lightweight convolutional prediction head $h_{\mathrm{trav}}$, while $F_{\mathrm{ground}}$ is used only for semantic alignment during training.
The cost-to-go head \(h_{ctg}\) (\vgnref{Figure}{ctg}) then receives the traversability map \(T_t\) together with a spatial goal representation \(\bar{g}_t\) to generate the dense goal-conditioned cost-to-go representation \(V_t\in\mathbb{R}^{H\times W}\). During inference, the target point goal \(g_t\) is first projected into the image space to construct the corresponding spatial goal representation \(\bar{g}_t\). The \(h_{ctg}\) first constructs a Gaussian goal map \(G_t\) and normalized unit-direction field \(U_t\) from \(\bar{g}_t\), where \(G_t\) provides a dense spatial goal prior and \(U_t\) encodes pixel-wise directional cues toward the target location. In parallel, normalized coordinate features are fused with the traversability-aware features to preserve spatial layout information. The resulting goal-conditioned representation \(F_{goal}=[G_t;U_t]\) is then used to modulate the traversability-aware features \(F_{trav}\) through FiLM conditioning:
\(
F_{plan}=\gamma(F_{goal})\odot F_{trav}+\beta(F_{goal}),
\)
where \(\gamma(\cdot)\) and \(\beta(\cdot)\) denote learned modulation functions. 
\begin{wrapfigure}{r}{0.35\textwidth}
\centering
\includegraphics[width=0.35\textwidth]{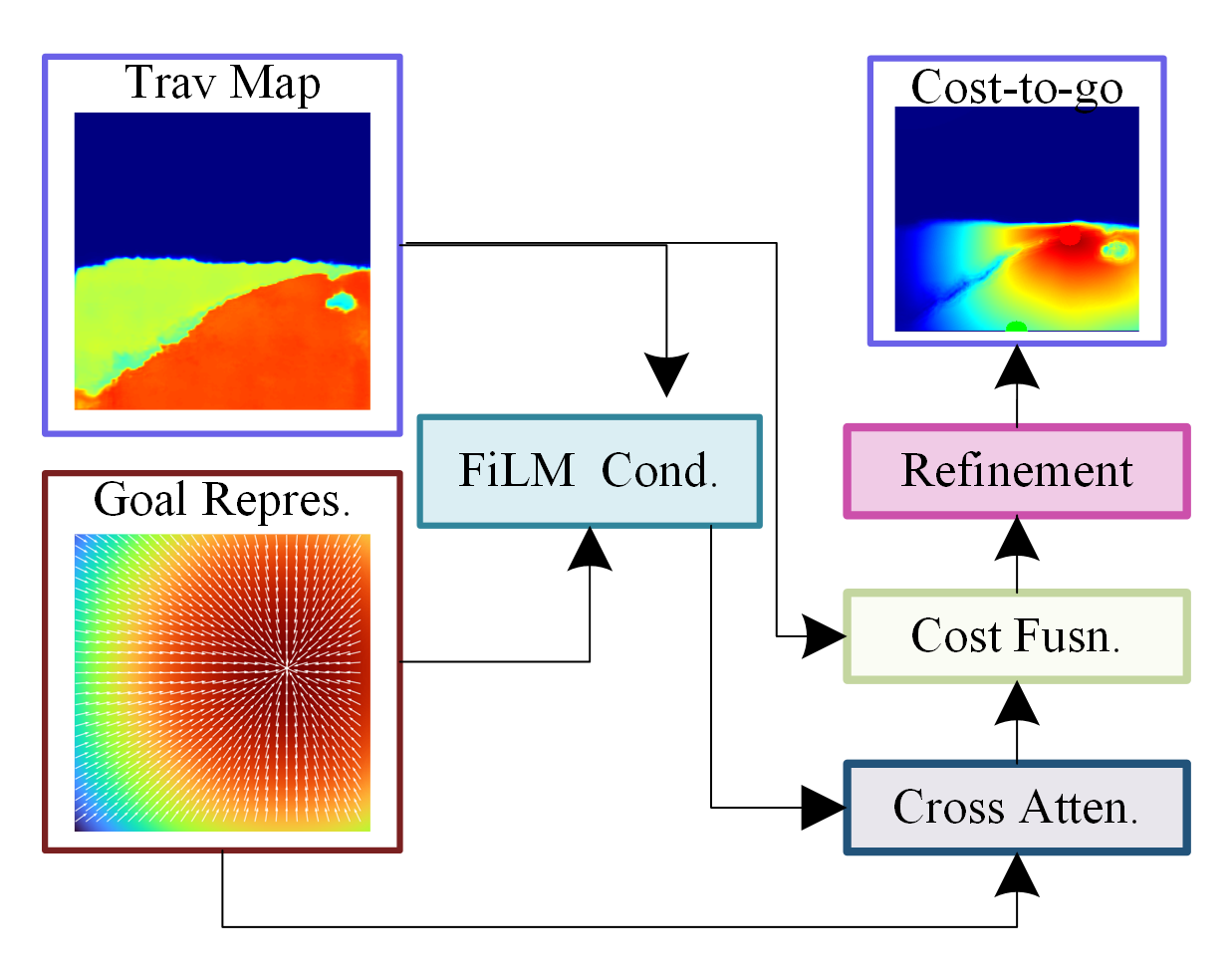}
\vspace{-8mm}
\caption{Cost-to-go head.}
\label{ctg}
\vspace{-1.5em}
\end{wrapfigure}
This conditioning modulates the traversability-aware features into goal-aware planning representations by modulating the feature maps according to the spatial goal location and directional context.  While FiLM conditioning provides local goal-aware feature modulation, lightweight cross-attention refinement is further applied between \(F_{plan}\) and the goal-conditioned features \(F_{goal}\) to propagate planning-aware contextual interactions across spatial regions, producing the contextual planning representation \(F_{ctx}\). Traversability-aware cost fusion further reintegrates the traversability structure \(T_t\) into \(F_{ctx}\) to preserve terrain-aware planning cues, followed by residual refinement to obtain the final planning representation \(F_{final}\). Finally, a lightweight \(1\times1\) convolutional prediction layer produces the dense cost-to-go representation \(V_t\). During training, the traversability and cost-to-go predictions are optimized using Huber loss:
\(
L_{trav}=\mathrm{Huber}(T_t,\bar{T}_t)
\)
and
\(
L_{ctg}=\mathrm{Huber}(V_t,\bar{V}_t).
\)
The overall training objective is defined as
\(
L=L_{trav}+\lambda_1L_{ctg}+\lambda_2L_{sem}.
\)
\vspace{-1em}
\subsection{Navigation with the Learned Representation}\label{n}
\vspace{-0.5 em}
Given the predicted traversability map \(T_t\), goal-conditioned
cost-to-go representation \(V_t\), and projected goal \(\bar{g}_t\), a
downstream planner \(\mathcal{P}\) generates an image-space waypoint
sequence from the bottom-center image location toward the projected goal.
We use ``value'' in the optimal-control sense of a goal-conditioned
cost-to-go function, where lower values indicate lower predicted navigation
cost. The traversability map defines the feasible navigation region, while
the learned value representation provides goal-directed planning guidance.
We additionally derive an obstacle-clearance cost
\(C_t^{\mathrm{clr}}\) from \(T_t\), and define the shared spatial planning
cost as
\begin{equation}
\Phi_t(x)
=
\lambda_V V_t(x)
+
\lambda_C C_t^{\mathrm{clr}}(x).
\label{eq:planning_cost}
\end{equation}
The planner uses this representation to generate collision-aware waypoints
toward \(\bar{g}_t\). We apply this planning representation across multiple downstream planning strategies, with the navigation planner details provided in the \vgnref{Appendix}{app:planning_control}.
 A look-ahead target point is then selected from the planned path and
a lightweight controller converts it into control commands.
Specifically, given the target pixel location \(q_t=(x_t,y_t)\), the
controller computes the normalized image-space tracking error \(e_x\)
relative to the image center and predicts angular velocity through
proportional heading control,
\(
\omega=-k_{\omega}e_x,
\)
while the forward velocity \(v\) is adaptively scaled according to the
turning magnitude to preserve stable motion during navigation. Global
pose monitoring is further used for near-goal heading stabilization and
stopping logic to ensure smooth goal reaching.
\vspace{-0.5em}
\section{Experiments and Results}
\vspace{-0.7em}
\textbf{Experimental Setup.}
To evaluate our method, we aim to address the following questions:
(\textcolor[rgb]{0.92,0.55,0.12}{Q1}) Does VGN generalize across unseen environments?
(\textcolor[rgb]{0.92,0.55,0.12}{Q2}) Do high-resolution visual features improve planning representations?
(\textcolor[rgb]{0.92,0.55,0.12}{Q3}) How effectively does VGN perform closed-loop navigation in simulated environments?
(\textcolor[rgb]{0.92,0.55,0.12}{Q4}) Can VGN be deployed for real-world robot navigation?
To answer these questions, we train the proposed framework on the RUGD~\citep{wigness2019rugd}, RELLIS~\citep{jiang2021rellis}, and Cityscapes~\citep{cordts2016cityscapes} datasets and evaluate across multiple unseen outdoor datasets, simulated navigation environments, and real-world deployment scenarios using a Unitree Go2 quadruped robot equipped with an onboard Jetson Orin.

\textbf{Cross-Environment Generalization.\hspace*
{\fill}}
\begin{wrapfigure}{r}{0.60\textwidth} \vspace{-20pt}
\centering
\includegraphics[width=\linewidth]{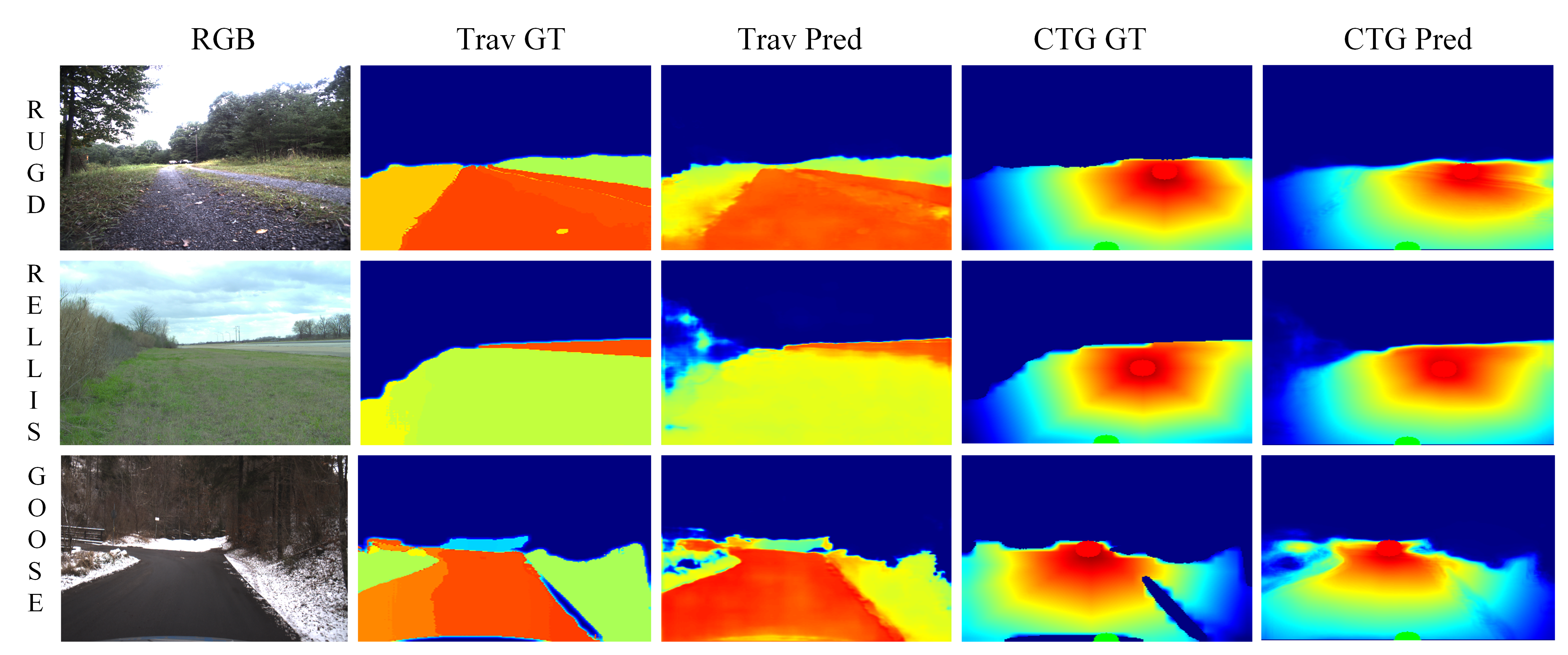}
\vspace{-2em}
\caption{\small Qualitative cross-environment generalization results across datasets.}
\label{fig:cross_env}
\vspace{-1em}
\end{wrapfigure}
To evaluate cross-environment generalization, we train the proposed framework on the RUGD dataset and evaluate it on the validation sets of RUGD, RELLIS, GOOSE~\citep{mortimer2024goose}, NaviTrace~\citep{windecker2025navitrace}, and Cityscapes without target-domain fine-tuning. We additionally train VGN on RELLIS and evaluate it across the same set of datasets, providing a complementary
assessment of cross-domain transfer. NaviTrace and Cityscapes introduce larger appearance and environmental shifts from the off-road training domains, allowing us to assess generalization beyond visually similar terrain settings. For traversability evaluation against teacher-generated traversability pseudo-labels, we report MAE, RMSE, IoU@0.5, and Pearson correlation. For goal-conditioned cost-to-go evaluation against teacher-generated cost-to-go pseudo-labels, we report MAE, RMSE, Pearson correlation, and Gradient Cosine Similarity. The quantitative cross-environment evaluation results are summarized in \vgnref{Table}{tab:cross_env}. 
\begin{table}[h]
\centering
\vspace{-1em}
\caption{\small Cross-environment generalization results against teacher-generated pseudo-labels.}
\vspace{-1em}
\label{tab:cross_env}
\small
\resizebox{0.75\linewidth}{!}{
\begin{tabular}{l|cccc|cccc}
\toprule

& \multicolumn{4}{c|}{\textbf{Traversability Metrics}}
& \multicolumn{4}{c}{\textbf{Cost-to-go Metrics}} \\

\cline{2-9}

\textbf{Train$\rightarrow$Test}
& \textbf{MAE}$\downarrow$
& \textbf{RMSE}$\downarrow$
& \textbf{IoU}$\uparrow$
& \textbf{Corr}$\uparrow$
& \textbf{MAE}$\downarrow$
& \textbf{RMSE}$\downarrow$
& \textbf{Corr}$\uparrow$
& \textbf{GradCos}$\uparrow$ \\

\midrule

RUGD$\rightarrow$RUGD
& 0.037
& 0.095
& 0.933
& 0.961
& 0.038
& 0.101
& 0.952
& 0.365 \\

RUGD$\rightarrow$RELLIS
& 0.060
& 0.136
& 0.880
& 0.857
& 0.048
& 0.115
& 0.968
& 0.383 \\

RUGD$\rightarrow$GOOSE
& 0.073
& 0.165
& 0.816
& 0.920
& 0.061
& 0.134
& 0.864
& 0.283 \\

RUGD$\rightarrow$NaviTrace
& 0.098
& 0.210
& 0.764
& 0.825
& 0.032
& 0.179
& 0.775
& 0.282 \\

RUGD$\rightarrow$Cityscapes
& 0.050
& 0.134
& 0.915
& 0.938
& 0.043
& 0.111
& 0.920
& 0.371 \\

\midrule

RELLIS$\rightarrow$RELLIS
& 0.047
& 0.116
& 0.903
& 0.939
& 0.039
& 0.106
& 0.932
& 0.408 \\

RELLIS$\rightarrow$RUGD
& 0.109
& 0.204
& 0.794
& 0.806
& 0.060
& 0.148
& 0.878
& 0.305 \\

RELLIS$\rightarrow$GOOSE
& 0.127
& 0.222
& 0.730
& 0.797
& 0.073
& 0.157
& 0.818
& 0.267 \\

RELLIS$\rightarrow$NaviTrace
& 0.185
& 0.281
& 0.651
& 0.657
& 0.108
& 0.207
& 0.715
& 0.251 \\

RELLIS$\rightarrow$Cityscapes
& 0.200
& 0.289
& 0.712
& 0.723
& 0.080
& 0.166
& 0.826
& 0.307 \\

\bottomrule
\end{tabular}
}
\vspace{-1em}
\end{table}
\vgnref{Figure}{fig:cross_env} further visualizes representative traversability and goal-conditioned cost-to-go predictions across the three environments. Across the evaluated domains, the results demonstrate meaningful traversability and goal-conditioned cost-to-go structure, although performance depends on the training distribution. The RUGD-trained model transfers relatively well, whereas the RELLIS-trained model shows larger cross-domain degradation. Overall, these results indicate non-trivial cross-domain transfer while highlighting its source dependence (\textcolor[rgb]{0.92,0.55,0.12}{Q1}). To complement the teacher-derived dense evaluation, we further evaluate traversability using the human pairwise annotations and Human Disagreement Rate (HDR) protocol used by CHUNGUS~\citep{schreiber2025you}. HDR measures the rate at which the relative traversability predicted for a pair of annotated pixels disagrees with the corresponding human judgment.
For a threshold $\tau \in \{0.1, 0.25, 0.5\}$, one pixel is considered more
or less traversable than the other only when their predicted traversability
scores differ by more than $\tau$; otherwise, they are treated as equally
traversable. VGN is trained only on RUGD using teacher-generated pseudo-labels based on semantic traversability priors, without pairwise human supervision, and is evaluated zero-shot on the unseen CHUNGUS real-world images (\textcolor[rgb]{0.92,0.55,0.12}{Q1}). In contrast, CHUNGUS and W-RIZZ are trained directly using sparse human pairwise traversability labels. Despite this different supervision strategy, VGN remains competitive and achieves the lowest HDR@0.5, suggesting stronger agreement with human judgments under a coarser traversability distinction, as shown in \vgnref{Table}{tab:hdr}.
\begin{table}[t]
\centering
\begin{minipage}[t]{0.46\textwidth}
\centering
\caption{\small Independent Traversability Evaluation.}
\vspace{-1em}
\label{tab:hdr}
\small
\renewcommand{\arraystretch}{1.1}
\resizebox{\linewidth}{!}{
\begin{tabular}{lccc}
\toprule
Method & HDR@0.1$\downarrow$ & HDR@0.25$\downarrow$ & HDR@0.5$\downarrow$ \\
\midrule
WVN & 0.494 & 0.428 & 0.367 \\
W-RIZZ & 0.269 & \underline{0.218} & 0.291 \\
Chungus & \textbf{0.159} & \textbf{0.126} & 0.287 \\
VGN & \underline{0.217} & 0.232 & \textbf{0.261} \\
\bottomrule
\end{tabular}
}
\end{minipage}
\hfill
\begin{minipage}[t]{0.5\textwidth}
\centering
\caption{\footnotesize Traversability evaluation using semantic-label-derived GT.}
\vspace{-1em}
\label{tab:semantic_trav}
\small
\renewcommand{\arraystretch}{0.6}
\resizebox{\linewidth}{!}{
\begin{tabular}{llcccc}
\toprule
Dataset & Method & MAE$\downarrow$ & RMSE$\downarrow$ & IoU$\uparrow$ & Corr.$\uparrow$ \\
\midrule
\multirow{2}{*}{RUGD}
& Teacher & 0.085 & 0.176 & \textbf{0.664} & 0.861 \\
& VGN & \textbf{0.082} & \textbf{0.169} & 0.663 & \textbf{0.874} \\
\midrule
\multirow{2}{*}{Cityscapes}
& Teacher & \textbf{0.042} & \textbf{0.129} & \textbf{0.936} & \textbf{0.957} \\
& VGN & 0.056 & 0.138 & 0.929 & 0.952 \\
\bottomrule
\end{tabular}
}
\end{minipage}
\vspace{-2.2em}
\end{table}
Moreover, we evaluate both the teacher and student against traversability labels derived from the human-annotated semantic labels of RUGD and Cityscapes. We map the annotated terrain categories to traversability values using the midpoints of the predefined ranges in \vgnref{Appendix Table}{tab:trav_prior}. As shown in \vgnref{Table}{tab:semantic_trav}, both the teacher and student demonstrate good agreement with the semantic-label-derived references, particularly on Cityscapes. The relatively lower IoU on RUGD is mainly attributed to mulch regions, where GroundedSAM frequently associates mulch with higher-traversability terrain categories, resulting in higher teacher traversability scores and similar student predictions (see \vgnref{Appendix}{app:semantic_trav}).

\textbf{Effect of High-Resolution Features on Planning Representations.}
To analyze the effect of high-resolution visual features on planning representations, we evaluate our framework using three frozen visual backbones: ResNet50, DINO, and LoftUp. For each scenario, the teacher model first generates traversability and cost-to-go (CTG) representations, and then the planner is used to obtain the reference path. We then replace the frozen student backbone with each visual encoder and generate planned paths under the identical planning setup. 
\begin{wrapfigure}{r}{0.65\textwidth}
    \centering
    \includegraphics[width=\linewidth]{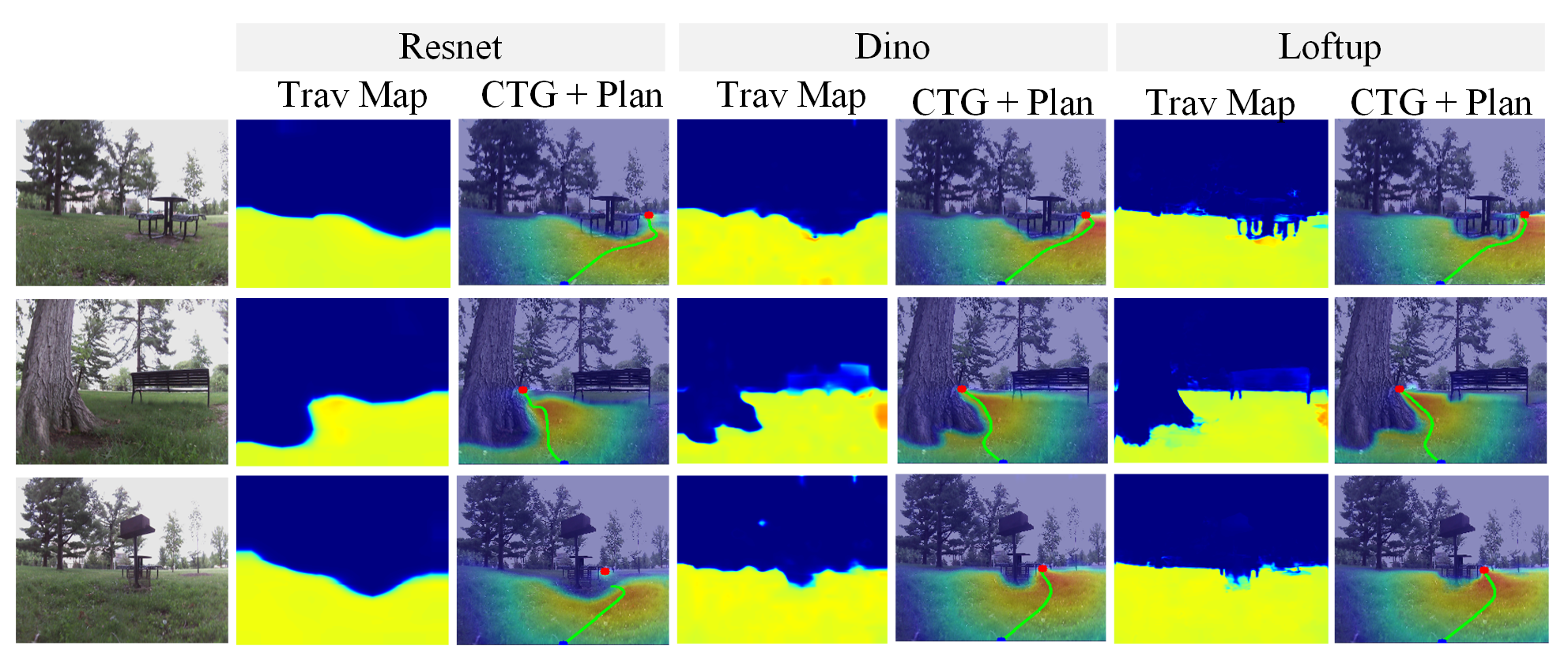}
    \vspace{-1.5em}
    \caption{\small Qualitative comparison of planning representations generated using different frozen visual backbones.}
    
    \label{fig:hrf_planning}
    \vspace{-1.0em}
\end{wrapfigure}
The evaluated scenarios are unseen during training (\textcolor[rgb]{0.92,0.55,0.12}{Q1}) and contain cluttered outdoor environments that require stronger spatial reasoning and boundary understanding. \vgnref{Figure}{fig:hrf_planning} shows qualitative comparisons on three representative scenarios. Compared to ResNet, both DINO and LoftUp produce more spatially consistent traversability and planning representations, resulting in smoother and more goal-consistent paths (\textcolor[rgb]{0.92,0.55,0.12}{Q2}).
\begin{wraptable}{r}{0.5\textwidth}
\centering
\vspace{-1.5em}
\caption{\small Open-loop planning evaluation using different frozen visual backbones.}
\vspace{-1em}
\label{tab:planning_metrics}
\resizebox{\linewidth}{!}{
\begin{tabular}{lcccc}
\toprule
Method & Path Efficiency$\uparrow$ & End Err$\downarrow$ & Path Dev$\downarrow$ & Smooth$\downarrow$ \\
\midrule
ResNet & 0.5975 & 9.4861 & 7.4111 & 0.0225 \\
DINO & 0.9132 & 4.3579 & \textbf{4.3392} & \textbf{0.0200} \\
LoftUp & \textbf{0.9217} & \textbf{4.1455} & 5.3434 & 0.0201 \\
\bottomrule
\end{tabular}
}
\vspace{-2em}
\end{wraptable}
Quantitative results in \vgnref{Table}{tab:planning_metrics} further show that stronger high-resolution visual features improve open-loop planning quality, as reflected by several metrics including path efficiency, endpoint error, path deviation, and path smoothness (\textcolor[rgb]{0.92,0.55,0.12}{Q2}). All planning metrics are evaluated in image space by comparing planner-generated paths from the student-predicted dense cost-to-go representations against teacher-generated reference paths under the identical planning setup.  As the LoftUp-based variant provides the strongest spatial consistency and planning representation quality, we therefore use it for all subsequent closed-loop navigation experiments.

\textbf{Closed Loop Navigation in Simulation}

To evaluate closed-loop navigation performance, we use the CMU Autonomous Exploration Development Simulator~\citep{zhang2020falco}, with its original forest environment and an external small city environment obtained from the Gazebo Models and Worlds Collection~\citep{gazebo_worlds}. We integrate the city environment into the CMU simulator framework and generate 100 randomized episodes with unique start--goal configurations in each environment, which are denoted as \textit{Forest} and \textit{City}. We conduct two complementary evaluation protocols. First, we compare VGN against iPlanner, ViPlanner, and POVNav using their complete navigation stacks in a fully closed-loop setting on unseen simulated environments. Within the VGN stack, we evaluate four downstream planning strategies over the learned CTG representation: conventional graph search augmented with learned CTG, CTG-based graph search without hard obstacle masking, direct gradient rollout, and gradient-guided sampling as detailed in \vgnref{Appendix}{app:planning_control} (\textcolor[rgb]{0.92,0.55,0.12}{Q1}) (\textcolor[rgb]{0.92,0.55,0.12}{Q3}). Second, to isolate the effect of traversability estimation, we evaluate the traversability predictions from WVN, W-RIZZ, CHUNGUS, and VGN using the same navigation module across identical navigation episodes. 
\vgnref{Table}{tab:sim_nav} reports the success rate and standard Success weighted by Path Length (SPL), together with 95\% confidence intervals. An episode is considered successful if the robot reaches the target goal within a distance threshold of 0.5~m without collision. Standard SPL evaluates navigation performance across all episodes by jointly accounting for success and path efficiency. We additionally report conditional SPL, which measures path efficiency only over successful episodes, in \vgnref{Appendix Table}{sspl}. For the complete navigation-stack evaluation, VGN achieves competitive closed-loop navigation performance. In Forest, all VGN variants except CTG-based graph search achieve higher success rates than the evaluated baselines, with the CTG-augmented graph-search variant achieving the highest success rate of 80\% and 0.682 SPL, followed by direct gradient rollout (68\%) and gradient-guided sampling (65\%), compared with 64\% success and 0.639 SPL for the strongest baseline. In City, the direct gradient rollout achieves 71\% success, comparable to ViPlanner (70\%), while the CTG-augmented graph-search and gradient-guided sampling variants remain close at 68\%, followed by the CTG-based graph-search variant at 60\%. Although ViPlanner achieves the highest SPL in City (0.699), the direct gradient variant remains competitive with the second-highest SPL (0.679). These results highlight the versatility of the learned CTG representation across different downstream planning mechanisms. Notably, direct gradient rollout demonstrates that the learned CTG can drive navigation without graph search or trajectory sampling, achieving higher observed success rates than all evaluated baselines in both environments.
\begin{table}[H]
\centering
\footnotesize
\setlength{\tabcolsep}{3pt}
\renewcommand{\arraystretch}{1.08}
\vspace{-1em}
\caption{Closed-loop navigation performance across Forest and City simulation environments.
Values in brackets denote 95\% confidence intervals.}
\vspace{-1em}
\label{tab:sim_nav}

\resizebox{\linewidth}{!}{%
\begin{tabular}{ll|cc|cc}
\toprule

\multirow{2}{*}{\textbf{Evaluation Protocol}}
& \multirow{2}{*}{\textbf{Method}}
& \multicolumn{2}{c|}{\textbf{Forest}}
& \multicolumn{2}{c}{\textbf{City}}
\\

\cmidrule(lr){3-4}
\cmidrule(lr){5-6}

&
& \textbf{Success} $\uparrow$
& \textbf{SPL} $\uparrow$
& \textbf{Success} $\uparrow$
& \textbf{SPL} $\uparrow$ \\

\midrule

\multirow{7}{*}{Complete Navigation Stack}

& iPlanner
& 64.0\% [54.2, 72.7]
& 0.639 [0.548, 0.730]
& 65.0\% [55.3, 73.6]
& 0.649 [0.558, 0.739]
\\

& ViPlanner
& 55.0\% [45.2, 64.4]
& 0.546 [0.447, 0.644]
& \underline{70.0\% [60.4, 78.1]}
& \textbf{0.699 [0.609, 0.789]}
\\

& POVNav
& 55.0\% [45.2, 64.4]
& 0.465 [0.381, 0.549]
& 21.0\% [14.2, 30.0]
& 0.173 [0.109, 0.243]
\\

& VGN (CTG-augmented graph-search)
& \textbf{80.0\% [71.1, 86.7]}
& \textbf{0.682 [0.610, 0.751]}
& 68.0\% [58.3, 76.3]
& 0.659 [0.569, 0.746]
\\

& VGN (CTG-augmented graph-search w/o heuristic)
& \textbf{80.0\% [71.1, 86.7]}
& \underline{0.655[0.583, 0.722]}
& 62.0\% [52.2, 70.9]
& 0.572[0.480, 0.661]
\\
& VGN (CTG-based graph-search)
& 52.0\% [42.0, 62.0]
& 0.495[0.400, 0.590]
& 60.0\% [50.0, 69.0]
& 0.596 [0.499, 0.693]
\\

& VGN (direct gradient)
& \underline{68.0\% [58.3, 76.3]}
& 0.580[0.498, 0.661]
& \textbf{71.0\% [61.5, 79.0]}
& \underline{0.679 [0.591, 0.765]}
\\

& VGN (gradient-based sampling)
& 65.0\% [55.3, 73.6]
& 0.600 [0.509, 0.687]
& 68.0\% [58.3, 76.3]
& 0.672 [0.581, 0.763]
\\

\midrule

\multirow{5}{*}{
\shortstack[l]{
Traversability Estimator\\
+ Fixed Navigation Module
}}

& WVN
& 2.0\% [0.6, 7.0]
& 0.020 [0.000, 0.049]
& 49.0\% [39.4, 58.7]
& 0.471 [0.377, 0.567]
\\

& W-RIZZ
& 64.0\% [54.2, 72.7]
& 0.631 [0.537, 0.723]
& 11.0\% [6.3, 18.6]
& 0.109 [0.050, 0.170]
\\

& CHUNGUS
& 70.0\% [60.4, 78.1]
& 0.697 [0.607, 0.786]
& \underline{63.0\% [53.2, 71.8]}
& \underline{0.617 [0.522, 0.710]}
\\

& VGN (RUGD)
& \underline{72.0\% [62.5, 79.9]}
& \underline{0.717 [0.628, 0.806]}
& 57.0\% [47.2, 66.3]
& 0.568 [0.469, 0.666]
\\

& VGN (Cityscapes)
& \textbf{81.0\% [72.2, 87.5]}
& \textbf{0.806[0.727, 0.877]}
& \textbf{73.0\% [63.6, 80.7]}
& \textbf{0.724 [0.637, 0.809]}
\\

\bottomrule
\end{tabular}%
}
\vspace{-2em}
\end{table}
  With a fixed navigation stack, VGN achieves 72\% success in Forest and 57\% in City, demonstrating competitive performance among the evaluated traversability estimators. To further examine how the training-data distribution affects traversability estimation, we also train VGN on Cityscapes and evaluate its learned traversability representation under the fixed navigation stack. The Cityscapes-trained traversability representation improves to 81\% success and 0.806 SPL in Forest, and 73\% success and 0.724 SPL in City, achieving the best performance among the evaluated traversability estimators in both environments. Overall, VGN demonstrates strong closed-loop navigation performance across both evaluation protocols (Q3). To isolate the contribution of the learned cost-to-go representation, we replace the CTG with continuous traversability within the CTG-augmented graph-search planner, while keeping all other planning components unchanged. As shown in \vgnref{Table}{tab:ctg_ablation}, 
\begin{wraptable}{r}{0.5\textwidth}
\centering
\vspace{-1.0em}
\caption{\small Effect of CTG on navigation.}
\label{tab:ctg_ablation}
\vspace{-1em}
\scriptsize
\begin{tabular}{lcccc}
\toprule
& \multicolumn{2}{c}{\textbf{Forest}}
& \multicolumn{2}{c}{\textbf{City}} \\
\cmidrule(lr){2-3}\cmidrule(lr){4-5}

\textbf{Input}
& \textbf{Success}
& \textbf{SPL}
& \textbf{Success}
& \textbf{SPL} \\
\midrule

Traversability
& 80.0\% & 0.668
& 64.0\% & 0.614 \\

Learned CTG
& \textbf{80.0\%} & \textbf{0.682}
& \textbf{68.0\%} & \textbf{0.659} \\

\bottomrule
\end{tabular}

\vspace{-3em}
\end{wraptable}

CTG-guided planning improves the success rate from 64\% to 68\% and SPL from 0.614 to 0.659 in City, while maintaining the same success rate in Forest with a slight SPL improvement from 0.668 to 0.682. Since the downstream graph-based planner already searches over the current image-space grid, traversability alone can be sufficient in broad, open regions with large free corridors, as observed in Forest. In more constrained settings, however, locally traversable regions may differ in their downstream connectivity to the goal. These results highlight the environment-dependent benefits of learned CTG, where the modest improvement in City suggests that CTG can capture downstream route structure beyond local traversability and provide additional goal-directed guidance. Beyond this, \vgnref{Table}{tab:teacher_student_ablation} further compares different combinations of teacher- and student-predicted traversability and cost-to-go representations within the same CTG-augmented graph-search planner. For each configuration, the CTG is computed using Dijkstra or predicted by the learned CTG head, conditioned on the traversability map specified in the corresponding row.
\begin{table}[h]
\centering
\vspace{-1em}
\caption{ \small
Teacher--student ablation for closed-loop navigation and inference efficiency.
}
\vspace{-0.6em}
\label{tab:teacher_student_ablation}
\resizebox{1\linewidth}{!}{
\begin{tabular}{cc|cc|cc|cccc}
\toprule

\multirow{2}{*}{\textbf{Traversability}} &
\multirow{2}{*}{\textbf{CTG}} &
\multicolumn{2}{c|}{\textbf{Forest}} &
\multicolumn{2}{c|}{\textbf{City}} &
\multicolumn{4}{c}{\textbf{Runtime (RTX 4090)}} \\

\cline{3-10}

&
&
\textbf{Success}$\uparrow$ &
\textbf{SPL}$\uparrow$ &
\textbf{Success}$\uparrow$ &
\textbf{SPL}$\uparrow$ &
\textbf{Trav. (ms)}$\downarrow$ &
\textbf{CTG (ms)}$\downarrow$ &
\textbf{Total (ms)}$\downarrow$ &
\textbf{FPS}$\uparrow$ \\

\midrule

Teacher (GroundedSAM) & Teacher (Dijkstra)
& 67\%
& 0.559
& 48\%
& 0.442
& $461.0 \pm 21.1$
& $12.8 \pm 5.0$
& $473.8 \pm 20.7$
& 2.11 \\

VGN (Learned) & Teacher (Dijkstra)
& \textbf{82\%}
& \textbf{0.692}
& 66\%
& 0.636
& --
& --
& --
& -- \\

Teacher (GroundedSAM) & VGN (Learned)
& 63\%
& 0.538
& 66\%
& 0.640
& --
& --
& --
& -- \\

VGN (Learned) & VGN (Learned)
& 80\%
& 0.682
& \textbf{68\%}
& \textbf{0.659}
& $\mathbf{35.2 \pm 3.5}$
& $\mathbf{7.5 \pm 1.3}$
& $\mathbf{42.7 \pm 3.8}$
& $\mathbf{23.44}$ \\

\bottomrule
\end{tabular}
}
\vspace{-1em}
\end{table}
The learned traversability representation provides a smoother and more planner-compatible estimate than the raw teacher output. The learned CTG preserves comparable goal-conditioned planning behavior while amortizing deterministic Dijkstra-based CTG computation into a feed-forward prediction. With student traversability fixed, Dijkstra and learned CTG achieve 82\% and 80\% success in Forest, and 66\% and 68\% in City, respectively,  highlighting environment-dependent trade-offs of learned CTG rather than consistent navigation improvements over classical CTG. Although the teacher Dijkstra-based CTG is already efficiently computed on an $8\times$ downsampled grid ($28\times28$), VGN distills this cost structure into a dense $224\times224$ representation. On the RTX 4090, CTG computation time decreases from 12.8 to 7.5 ms, whereas traversability estimation decreases from 461.0 to 35.2 ms through student distillation. Thus, most of the measured inference latency reduction arises from traversability distillation rather than the learned CTG head. To assess the impact of learning CTG, we compare Dijkstra-derived and learned CTG using CTG-based graph search without hard obstacle masking and direct gradient rollout, while keeping traversability fixed across configurations (\vgnref{Table}{tab:ctg_planner_ablation}). From \vgnref{Table}{tab:ctg_planner_ablation}, we observe that both representations achieve comparable closed-loop navigation performance. Dijkstra CTG yields slightly higher success in three of the four configurations, whereas learned CTG performs better under gradient rollout in City (71\% vs. 69\%). These results suggest that learned CTG preserves much of the downstream planning utility of Dijkstra through amortized prediction, without requiring online Dijkstra computation to generate the CTG map. Furthermore, unlike conventional discrete Dijkstra computation, the learned CTG head supports gradient-based optimization, potentially enabling joint training with compatible differentiable planning modules. Together, these findings highlight the flexibility of learned CTG as a goal-conditioned planning representation that can be integrated with multiple downstream planning strategies. \vgnref{Figure}{fig:simdem} further shows representative closed-loop navigation episodes in the Forest and City environments, including the executed robot trajectory and a representative timestep showing the predicted traversability, goal-conditioned cost-to-go, and image-space plan. Moreover, we report motion smoothness in \vgnref{Figure}{fig:motion_smoothness}  using mean jerk and mean yaw rate, where lower values indicate

\begin{table}[h]
\centering
\vspace{-1em}
\caption{\small{Effect of CTG source on graph search and gradient rollout.}}
\label{tab:ctg_planner_ablation}
\scriptsize
\vspace{-1em}
\setlength{\tabcolsep}{5pt}
\renewcommand{\arraystretch}{1.0}
\begin{tabular}{@{}l|cc|cc|cc|cc@{}}
\hline
\multirow{3}{*}{CTG}
& \multicolumn{4}{c|}{CTG-Based Graph Search}
& \multicolumn{4}{c}{Gradient Rollout} \\
& \multicolumn{2}{c|}{Forest}
& \multicolumn{2}{c|}{City}
& \multicolumn{2}{c|}{Forest}
& \multicolumn{2}{c}{City} \\
& Succ. & SPL & Succ. & SPL
& Succ. & SPL & Succ. & SPL \\
\hline
Dijkstra
& \textbf{55\%} & \textbf{0.521}
& \textbf{62\%} & \textbf{0.615}
& \textbf{72\%} & \textbf{0.640}
& 69\% & 0.677 \\
Learned
&52\% & 0.495
& 60\% & 0.596
& 68\% & 0.580
& \textbf{71\%} & \textbf{0.679} \\
\hline
\end{tabular}
\end{table}
\vspace{-1em}

\begin{figure} [h]
\centering
\includegraphics[width=0.8\linewidth]{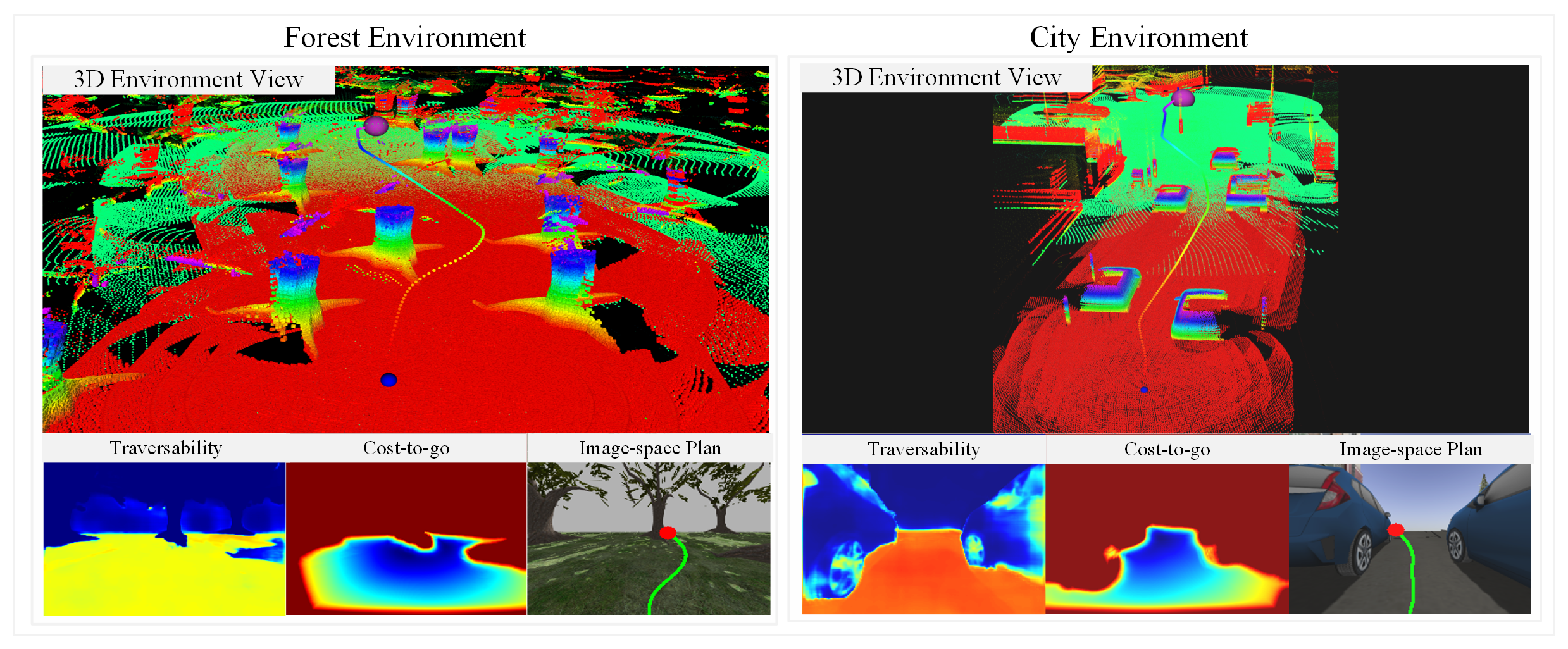}
\vspace{-1em}
\caption{\small Closed-loop navigation demonstration in simulation environments.}
\label{fig:simdem}
\vspace{-1em}
\end{figure}
smoother motion. VGN achieves the lowest values for both metrics under complete navigation 
\begin{figure}[h]
    \centering
    \includegraphics[width=0.9\linewidth]{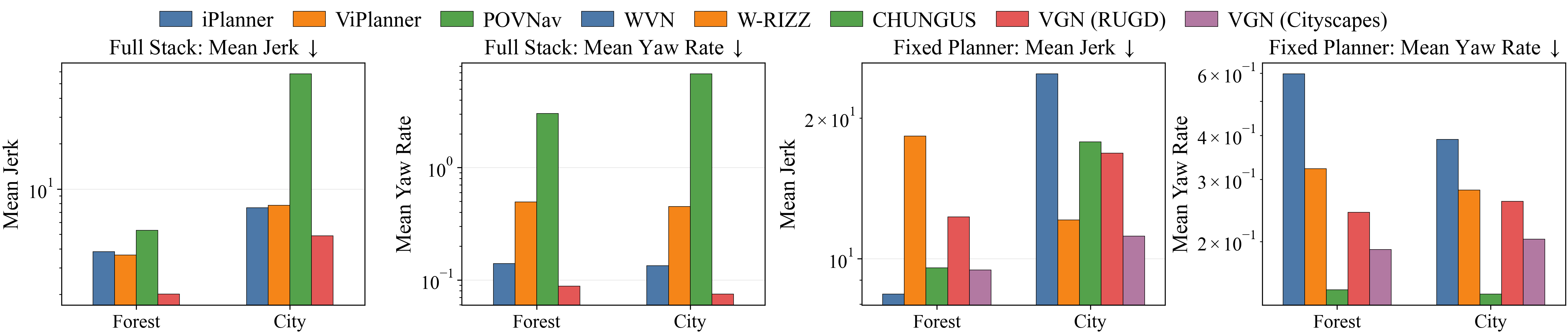}
    \vspace{-0.5em}
    \caption{Motion smoothness comparison of different methods.}
    \label{fig:motion_smoothness}
    \vspace{-2em}
\end{figure}
stack, while under the fixed planner, Cityscapes-trained VGN achieves the lowest mean jerk and CHUNGUS the lowest mean yaw rate across both environments. 
Together, all these results demonstrate that VGN achieves effective closed-loop navigation while maintaining smooth motion across diverse simulated environments (\textcolor[rgb]{0.92,0.55,0.12}{Q1}) (\textcolor[rgb]{0.92,0.55,0.12}{Q3}). Moreover, the learned CTG can be integrated with different downstream planning strategies, highlighting its planner-agnostic utility.

\textbf {Real-World Robot Navigation Demonstration.}
To evaluate real-world deployment capability, we deploy VGN on a Unitree Go2 quadruped robot equipped with an onboard Jetson Orin across diverse navigation scenarios (\textcolor[rgb]{0.92,0.55,0.12}{Q1}, \textcolor[rgb]{0.92,0.55,0.12}{Q4}). We evaluate the system under different terrain layouts, visual conditions, and illumination settings, including both daytime and evening navigation. \vgnref{Figure}{rd} in \vgnref{Appendix}{nd} shows representative closed-loop deployments. Each example includes a third-person view together with a representative timestep showing the predicted traversability map, goal-conditioned cost-to-go representation, and corresponding image-space plan. Moreover, \vgnref{Table}{tab:runtime} summarizes the onboard computational cost of VGN, including the latency of each major component and the end-to-end RGB-to-local-motion plan pipeline. The system operates at approximately $1.40$~Hz with a peak GPU memory usage of $906.1$~MB, demonstrating practical onboard execution on the real robot.
\vspace{-0.2em}
\begin{table}[H]
\centering
\vspace{-1em}
\caption{\small Onboard runtime during real-robot deployment.}
\vspace{-0.5em}
\label{tab:runtime}
\vspace{-0.35em}

\renewcommand{\arraystretch}{0.85}
\setlength{\tabcolsep}{6pt}

\resizebox{0.95\linewidth}{!}{
\begin{tabular}{l c | l c}
\toprule
\textbf{Component} & \textbf{Latency (ms, mean $\pm$ std)}
& \textbf{Deployment Metric} & \textbf{Value} \\
\midrule

DINOv2 + LoftUp
& $482.0 \pm 6.2$
& \textbf{RGB-to-Local Motion Plan}
& $\mathbf{716.3 \pm 13.8}$ ms \\

Semantic Module + Traversability Head
& $51.9 \pm 1.8$
& 95th-percentile latency
& $733.9$ ms \\

Goal-conditioned CTG Head
& $111.6 \pm 2.6$
& Planning frequency
& $1.40$ Hz \\

Graph-based Planning
& $57.7 \pm 6.6$
& Peak GPU memory
& $906.1$ MB \\

\bottomrule
\end{tabular}
}
\vspace{-2em}
\end{table}

 Together, these demonstrations highlight the practical deployment of VGN for closed-loop navigation (\textcolor[rgb]{0.92,0.55,0.12}{Q4}) across diverse real-world conditions without environment-specific retraining.
\vspace{-1.5em}
\section{Limitations}
\vspace{-1em}
Our RGB-based representations do not explicitly model geometric depth or 3D scene structure, potentially leading to ambiguous traversability predictions in visually challenging regions such as tall grass or uneven terrain (\vgnref{Figure}{limitation} left in \vgnref{Appendix}{gpn}). Furthermore, image-space transition costs do not capture true 3D distances and are subject to perspective and terrain distortions. Similarly, due to the lack of explicit depth and scene geometry reasoning, projected image-space goals may occasionally fall onto foreground obstacles or partially occluded regions. While the proposed replanning mechanism can mostly recover by progressively updating local subgoals during navigation (\vgnref{Figure}{gp} in \vgnref{Appendix}{gpn}), the framework may still struggle in certain cases involving very nearby or large obstacles that heavily occlude the final goal direction. In addition, planning representation learning currently lacks explicit consideration of robot footprint and leg-level terrain interaction. As a result, even after generating a visually feasible path, individual legs may still interact with local terrain structures such as tree roots or cluttered obstacles while following the planned path (\vgnref{Figure}{limitation} right in \vgnref{Appendix}{gpn}). Additionally, errors in GroundingDINO–SAM pseudo-labels and manually defined traversability priors may propagate to the student, potentially limiting generalization to unseen environments. These limitations motivate future directions toward depth-aware planning representations, predictive world modeling for future cost-to-go reasoning, more adaptive traversability supervision, and embodiment-aware navigation.

\vspace{-1.5em}
\section{Conclusions}
\vspace{-1em}
In this work, we introduced VGN, a modular visual navigation framework that learns traversability-aware and goal-conditioned planning representations directly from RGB observations. The proposed framework learns planning-oriented visual representations that can support multiple downstream navigation strategies across diverse outdoor environments. Through experiments across multiple outdoor datasets and real-world deployment on the Unitree Go2, we demonstrated effective RGB-based traversability estimation and cost-to-go-guided local planning without relying on trajectory-centric supervision. We believe the proposed formulation provides a promising direction toward visual navigation systems that explicitly learn dense goal-conditioned planning structure from monocular RGB observations. Furthermore, the framework highlights a meaningful middle ground between classical modular navigation pipelines and end-to-end learned navigation
systems.

\subsection*{AI use statement}
\vspace{-0.5em}
In this work, we used generative AI tools for assisting method implementation. We have not used generative AI tools for generating synthetic datasets, developing theoretical models or conceptual frameworks, formulating mathematical claims, proposing or refining hypotheses, designing or providing feedback on research methodology or experiments, cleaning or reformatting datasets, or interpreting results, and the rest of the required disclosure tasks are not applicable to this work. Additionally, we used generative AI tools for creating or debugging software code, brainstorming, drafting parts of the paper based on author-provided technical content, and refining the paper to improve presentation. We have reviewed all AI-assisted work. AI-assisted code was reviewed and tested for correctness by the authors, and AI-assisted text was reviewed and revised to ensure technical accuracy and consistency with the authors' intended meaning. We take responsibility for the final content of this work, including text, claims or artifacts produced with the aid of generative AI.

\subsection*{Ethics statement}
\vspace{-0.5em}
This work does not involve human subjects or the collection of private or sensitive data. All datasets used in this study are publicly available research datasets and were used in accordance with their respective terms and licenses. We are not aware of any significant ethical, privacy, security, legal, or conflict-of-interest concerns arising from this work.

\subsection*{Reproducibility statement}
\vspace{-0.5em}

To facilitate reproducibility, we provide the VGN source code,
navigation stack, and configuration files in the supplementary
materials and our \href{https://github.com/Masrur02/VGN}{GitHub repository}.
The accompanying \texttt{README} provides instructions for
environment setup, training, evaluation, and reproduction
of the reported results.


\subsubsection*{Acknowledgments}
\vspace{-0.5em}
This work was supported in part by the National Science 
Foundation (NSF) under Grant No. 2047169. 
We thank the anonymous reviewers and the Area Chair 
for their constructive feedback and valuable suggestions, 
which helped improve the quality and clarity of this work.

\bibliography{iclr2027_conference}
\bibliographystyle{iclr2027_conference}

\appendix
\section{Teacher Supervision Generation Details}

\subsection{Teacher Traversability Supervision}
We use a predefined set of terrain-aware semantic phrases to generate GroundingDINO region proposals and refine them into dense segmentation masks using SAM. We generate region proposals using a box confidence threshold of 0.15 and a text confidence threshold of 0.15. We assign manually defined traversability prior ranges to each detected terrain category and estimate the final traversability value of each region using
\(
T=a+p(b-a),
\)
where \(p\) denotes the GroundingDINO confidence score and \([a,b]\) represents the traversability prior range assigned to the detected terrain category. \vgnref{Table}{tab:trav_prior} summarizes the semantic traversability prior ranges used for teacher supervision generation. We aggregate overlapping semantic masks through weighted averaging to obtain the final dense traversability supervision map.
\begin{table}[h]
\centering
\footnotesize
\caption{Semantic traversability prior ranges used for pseudo traversability supervision generation.}
\label{tab:trav_prior}
\begin{tabular}{p{0.75\linewidth} c}
\toprule
Semantic Phrase & Traversability Range \\
\midrule
road, pavement, sidewalk, concrete & 0.75--1.0 \\

grass, lawn, soil, gravel & 0.5--0.75 \\

mulch, sand, dirt, snow, mud & 0.3--0.5 \\

tree, rock, boulder, building, fence, pole,
car, person, water, sky, bush, cloud & 0.0 \\
\bottomrule
\end{tabular}

\end{table}

\subsection{Teacher Cost-to-Go Supervision}
We generate dense cost-to-go supervision using traversability-aware Dijkstra propagation over the pseudo traversability map. We sample image-space goals from traversable regions within the upper 60\% of the image to encourage longer-range forward planning behaviors while avoiding trivial near-start goals close to the robot location at the bottom-center image region. \vgnref{Table}{tab:ctg_params} summarizes the parameters used for teacher cost-to-go supervision generation.
\begin{table}[h]
\centering
\footnotesize
\caption{Teacher cost-to-go generation parameters.}
\label{tab:ctg_params}
\begin{tabular}{l c}
\toprule
Parameter & Value \\
\midrule
Traversability threshold & 0.3 \\
Obstacle inflation radius & 2 \\
Cost map scale & 8 \\
Propagation weight $\alpha$ & 1.0 \\
Traversability penalty weight $\beta$ & 4.0 \\
Number of sampled goals & 1 \\
\bottomrule
\end{tabular}
\end{table}
We normalize the generated dense cost-to-go supervision into the range \([0,1]\) before using it for student training. \vgnref{Figure}{fig:teacher_supervision} shows representative teacher-generated traversability and cost-to-go supervision examples.

\begin{figure}[h]
\centering
\includegraphics[width=1.0\linewidth]{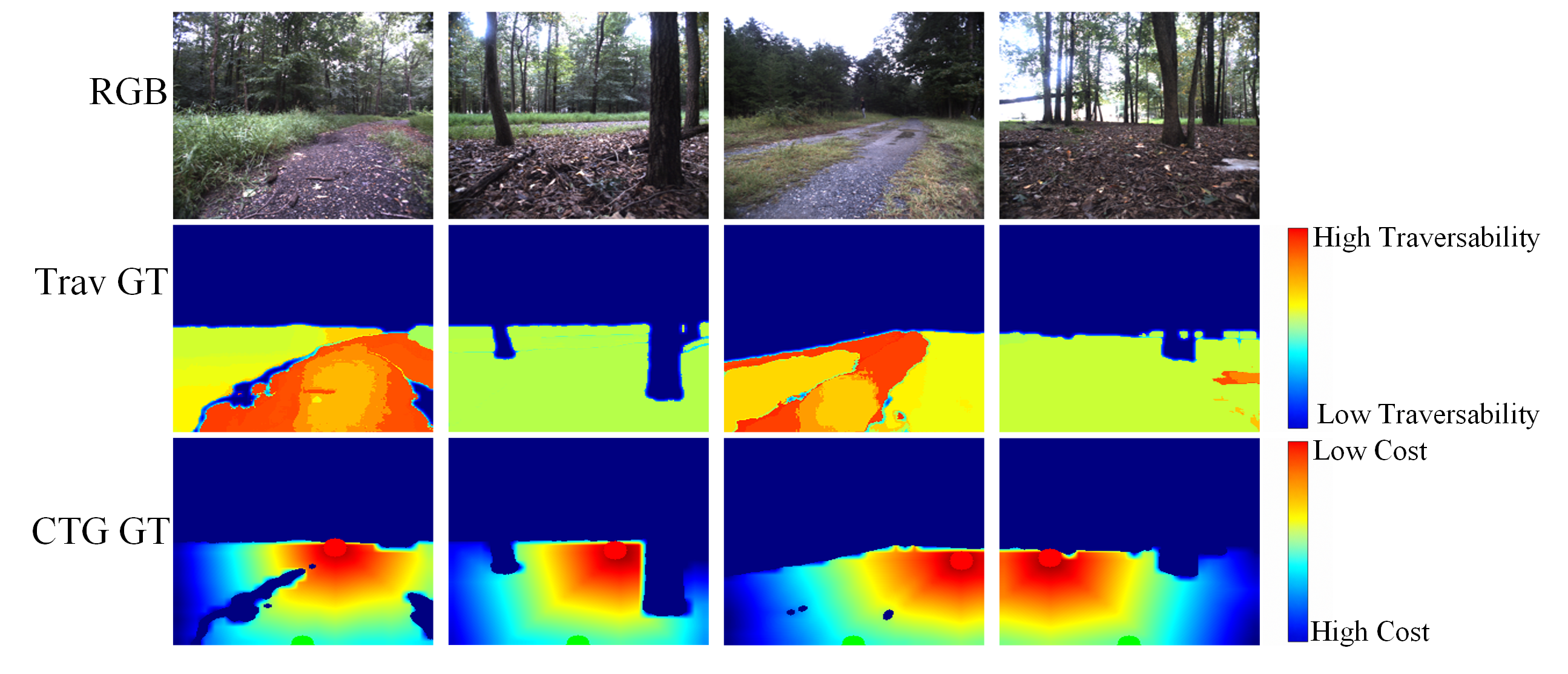}
\vspace{-2em}
\caption{Representative teacher-generated traversability and cost-to-go supervision examples. }
\label{fig:teacher_supervision}
\end{figure}

\section{Traversability Evaluation Independent of the Teacher}
\subsection{Semantic-Annotation-Based Traversability Evaluation}
\label{app:semantic_trav}

\paragraph{Traversability Reference Generation.}
To evaluate traversability independently of teacher-generated
pseudo-labels, we construct traversability reference maps
using the human-annotated semantic labels of RUGD and
Cityscapes. Each semantic category is mapped to the
corresponding traversability group defined in
\vgnref{Table}{tab:trav_prior}. We assign the midpoint of
each group's predefined traversability range, resulting
in reference scores of 0.875, 0.625, 0.4, and 0.0 for
highly traversable, moderately traversable, risky, and
non-traversable regions, respectively. Only pixels with
mapped semantic annotations are considered for evaluation.
Both the GroundedSAM teacher and VGN student are evaluated
against these references on identical annotated pixels
using MAE, RMSE, IoU@0.5, and Pearson correlation.

\paragraph{Qualitative Analysis and Discussion.}
\vgnref{Figure}{fig:semantic_trav_qual} presents representative
examples from RUGD and Cityscapes, including RGB images,
human semantic annotations, semantic-label-derived
traversability references, and predictions from the
GroundedSAM teacher and VGN student. Both models generally
produce traversability estimates consistent with the
annotation-derived references, particularly on Cityscapes,
where obstacles such as pedestrians are assigned low
traversability.

\begin{figure*}[t]
    \centering
    \includegraphics[width=\textwidth]{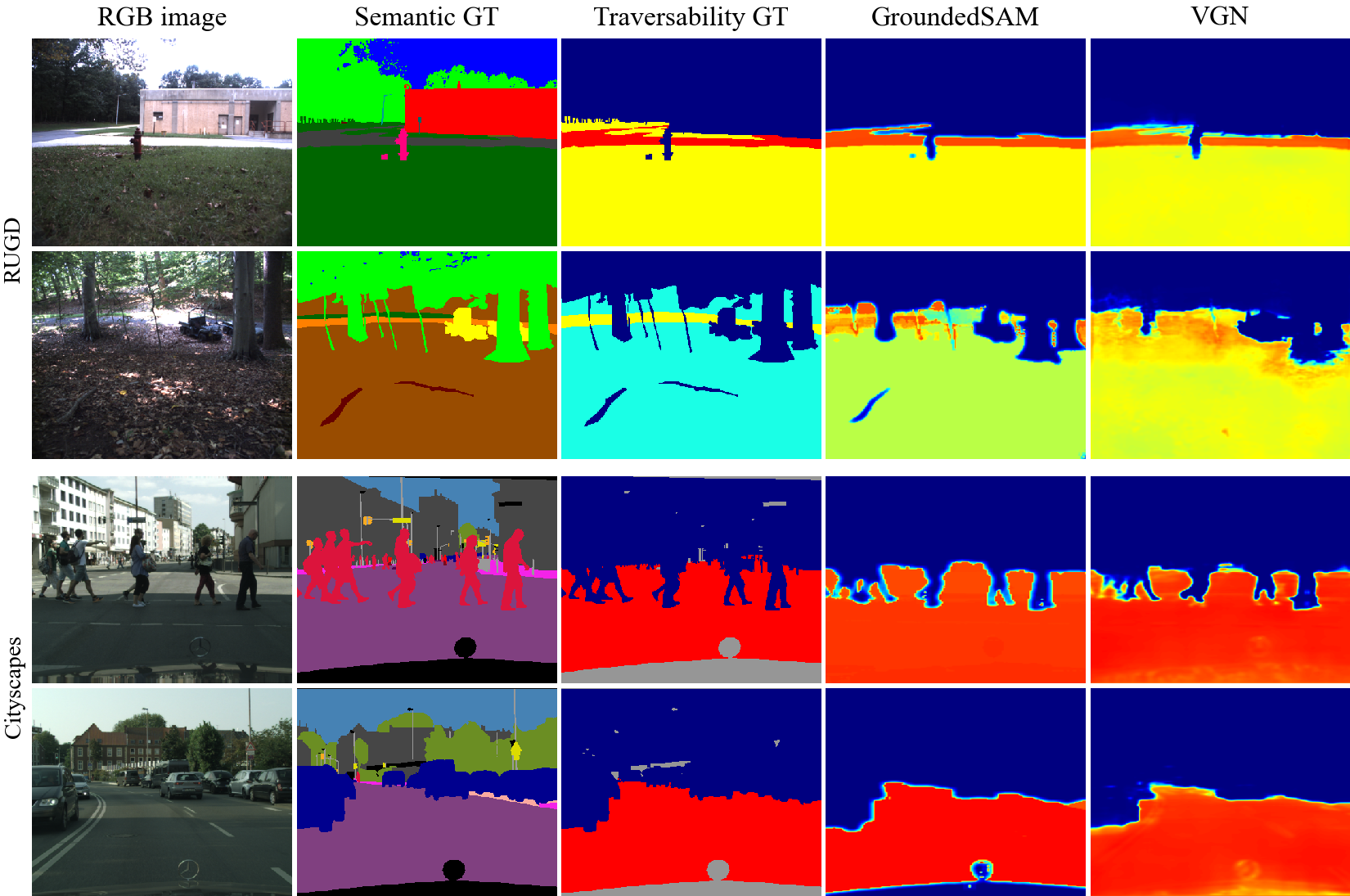}
    \caption{Qualitative traversability evaluation on
    RUGD and Cityscapes. From left to right: RGB images,
    human-annotated semantic labels, semantic-label-derived
    traversability references, GroundedSAM teacher
    predictions, and VGN student predictions.}
    \label{fig:semantic_trav_qual}
\vspace{-1.5em}
\end{figure*}

On RUGD, the relatively lower IoU is primarily associated
with mulch regions. As shown in
\vgnref{Figure}{fig:mulch_classwise}, mulch accounts for only
11.5\% of the evaluated pixels but contributes 67.9\%
and 70.1\% of the binary disagreements for GroundedSAM
and VGN, respectively. Other classes, including bush
and grass, contribute considerably less, indicating
that mulch is the dominant source of disagreement
under this evaluation protocol.

\begin{figure}[h]
    \centering
    \includegraphics[width=\linewidth]{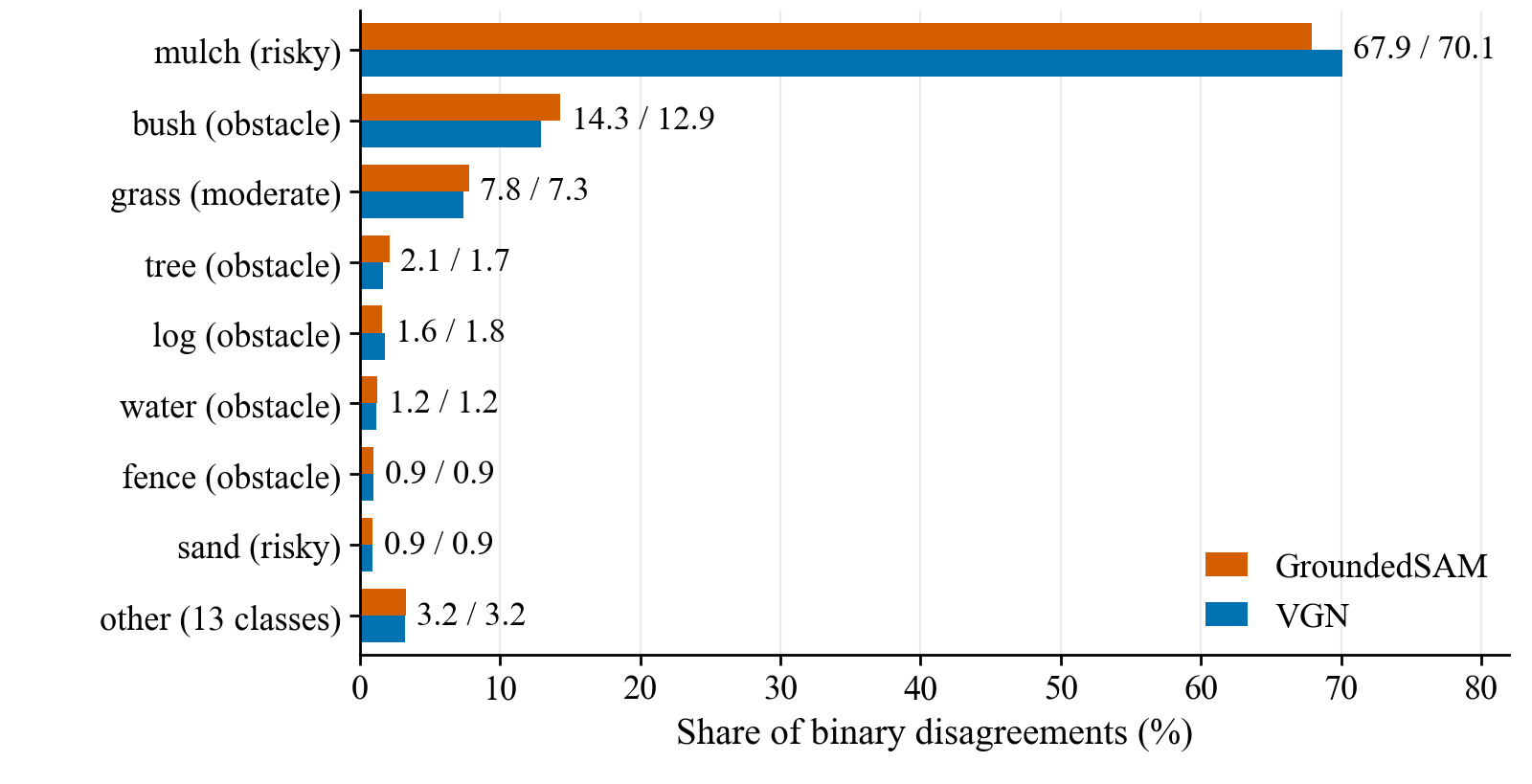}
    \caption{Class-wise contributions to binary
    traversability disagreements on RUGD at a threshold
    of 0.5, comparing GroundedSAM and VGN against
    semantic-label-derived references.}
    \label{fig:mulch_classwise}
\end{figure}

To investigate this discrepancy,
\vgnref{Figure}{fig:mulch_qual} illustrates GroundedSAM's
semantic detections on human-annotated mulch regions.
Rather than consistently identifying these regions
as mulch, GroundedSAM frequently produces overlapping
detections associated with higher-traversability
categories, such as pavement, soil, and grass.
These categories have traversability priors of
0.75--1.0 and 0.5--0.75, respectively, compared
with the predefined mulch range of 0.3--0.5.
Their contributions to the aggregated teacher
predictions therefore result in elevated traversability
scores, with a similar tendency observed in the
student predictions.

\begin{figure}[h]
    \centering
    \includegraphics[width=\linewidth]{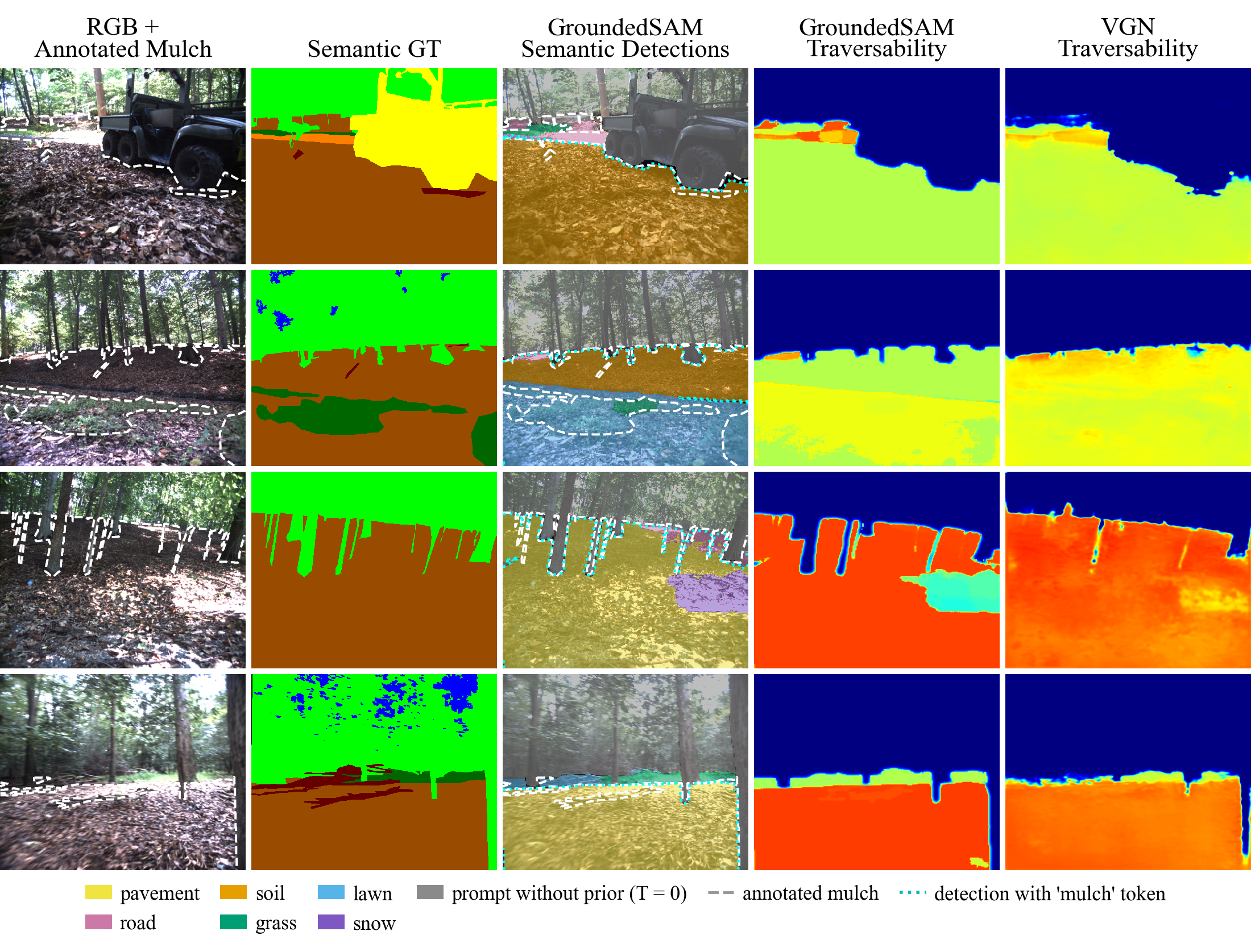}
    \caption{Qualitative analysis of GroundedSAM semantic
    detections on human-annotated mulch regions in RUGD.
    From left to right: RGB images with annotated mulch
    boundaries, semantic annotations, GroundedSAM semantic
    detections, teacher traversability predictions, and
    VGN student predictions.}
    \label{fig:mulch_qual}
    \vspace{-1em}
\end{figure}

Across the RUGD validation set, GroundedSAM and VGN
predict mean traversability scores of 0.635 and 0.656
on annotated mulch pixels, exceeding the semantic
reference midpoint of 0.4 by 0.235 and 0.256,
respectively. Relative to the upper bound of the
predefined mulch range (0.5), the mean predictions
are higher by 0.135 and 0.156. Consequently, 90.3\%
and 94.2\% of mulch pixels are predicted above the
IoU threshold of 0.5, contributing substantially
to the lower IoU on RUGD.

Importantly, these discrepancies reflect disagreement
with predefined semantic traversability priors rather
than directly measured physical traversability.
The actual traversability of mulch can vary with
terrain conditions and robot capabilities; thus,
higher predicted scores do not necessarily indicate
physical navigation failure, although their safety
cannot be established from semantic annotations alone.

\subsection{Independent Zero-Shot Traversability Evaluation on CaT}
\label{app:cat_eval}

To further assess traversability prediction independently of
teacher-generated pseudo-labels and predefined semantic
traversability priors, we conduct a zero-shot evaluation on
the CaT (CAVS Traversability) dataset~\citep{sharma2022cat},
which provides annotated off-road binary traversability
regions for three vehicle categories: sedan, pickup, and
off-road. Following CaT's vehicle-capability hierarchy, we
merge these three regions into a single binary navigability
mask to represent terrain accessible to an off-road-capable
platform (as our setup is off-road with a quadruped dog). We evaluate the RUGD-trained VGN model without
fine-tuning or adaptation to CaT. The predicted traversability
scores are thresholded to obtain binary navigability predictions
for comparison against the ground-truth masks. We use $\tau \in \{0.3, 0.4, 0.5\}$ to evaluate and
to examine threshold sensitivity. We report intersection-over-
union (IoU), F1-score, precision, and recall, comparing VGN
against W-RIZZ and CHUNGUS under the same evaluation protocol.

\begin{table}[h]
\centering
\caption{Zero-shot traversability evaluation on the CaT
validation set at different prediction thresholds.
Best results within each threshold are highlighted in bold.}
\label{tab:cat_eval}
\small
\setlength{\tabcolsep}{7pt}
\renewcommand{\arraystretch}{1.05}
\begin{tabular}{clcccc}
\toprule
$\tau$ & Method & IoU$\uparrow$ & F1$\uparrow$
& Prec.$\uparrow$ & Recall$\uparrow$ \\
\midrule
\multirow{3}{*}{0.3}
& VGN (RUGD) & \textbf{0.814} & \textbf{0.897}
& 0.896 & \textbf{0.899} \\
& W-RIZZ & 0.706 & 0.828 & 0.771 & 0.893 \\
& CHUNGUS & 0.806 & 0.893 & \textbf{0.945} & 0.846 \\
\midrule
\multirow{3}{*}{0.4}
& VGN (RUGD) & \textbf{0.802} & \textbf{0.890}
& 0.908 & \textbf{0.873} \\
& W-RIZZ & 0.687 & 0.815 & 0.835 & 0.796 \\
& CHUNGUS & 0.724 & 0.840 & \textbf{0.975} & 0.738 \\
\midrule
\multirow{3}{*}{0.5}
& VGN (RUGD) & \textbf{0.775} & \textbf{0.873}
& 0.928 & \textbf{0.824} \\
& W-RIZZ & 0.608 & 0.757 & 0.898 & 0.653 \\
& CHUNGUS & 0.548 & 0.708 & \textbf{0.987} & 0.552 \\
\bottomrule
\end{tabular}
\end{table}

As shown in \vgnref{Table}{tab:cat_eval}, VGN achieves the
highest IoU, F1-score, and recall across all evaluated
thresholds. At the primary threshold of $\tau=0.3$, VGN
obtains an IoU of $0.814$ and an F1-score of $0.897$,
compared with $0.806$ and $0.893$ for CHUNGUS,
respectively. Although CHUNGUS achieves higher precision,
VGN identifies a larger proportion of annotated navigable
regions, as reflected by its higher recall.
\begin{figure}[t]
    \centering
    \includegraphics[width=\linewidth]{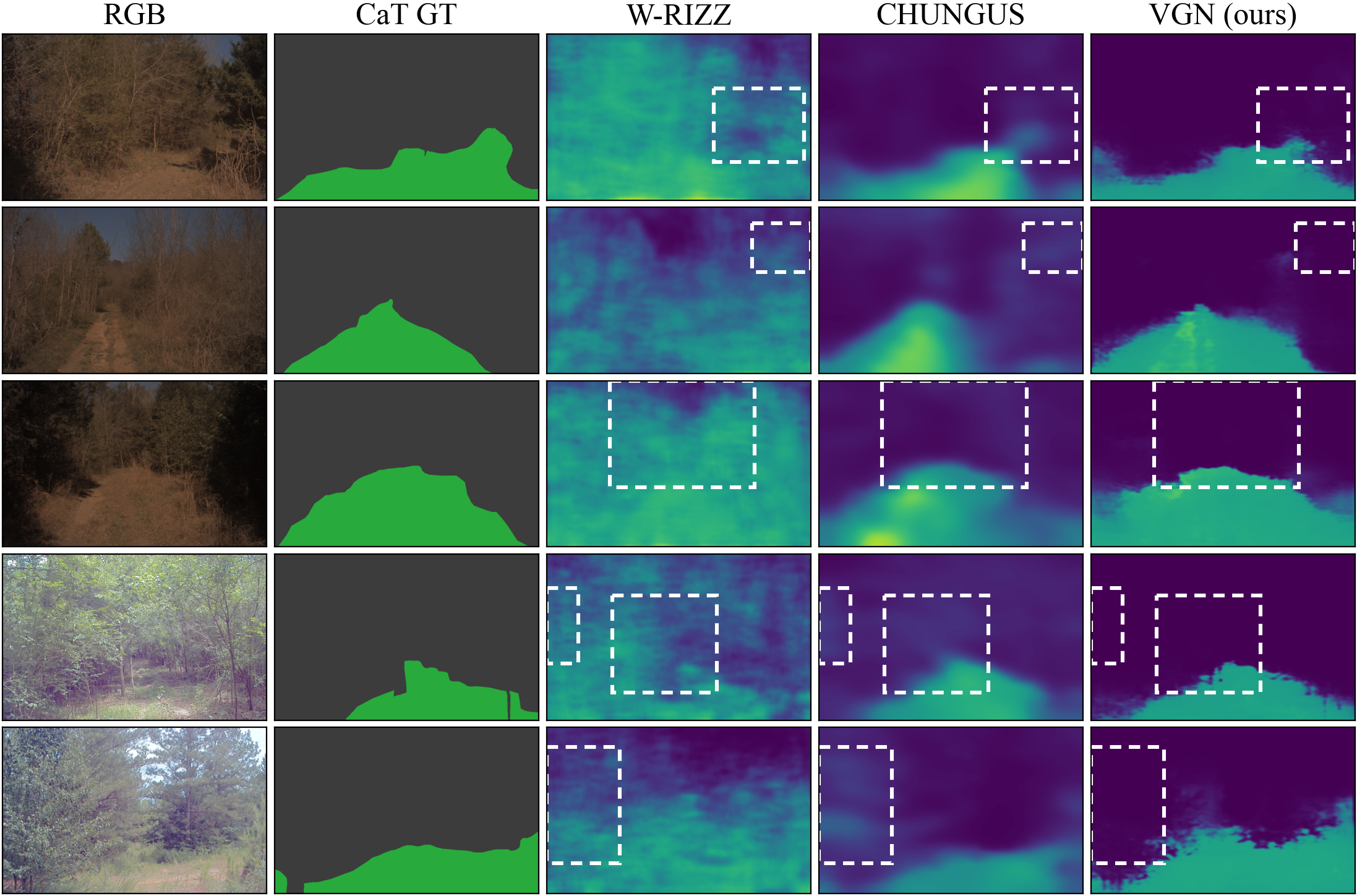}
    \caption{
    Qualitative comparison of zero-shot traversability
    predictions on the CaT validation set.
    From left to right: RGB images, CaT ground-truth
    navigability annotations, and traversability predictions
    from W-RIZZ, CHUNGUS, and VGN (ours).
    }
    \label{fig:cat_qualitative}
    \vspace{-1em}
\end{figure}

\vgnref{Figure}{fig:cat_qualitative} presents qualitative
comparisons across different off-road scenes.
VGN produces spatially coherent traversability predictions
that largely follow the annotated navigable ground regions
while suppressing responses in surrounding vegetation.
In comparison, W-RIZZ often produces more diffuse
traversability responses extending into non-navigable
regions, whereas CHUNGUS tends to produce more
conservative predictions with narrower navigable regions.
These observations are consistent with the quantitative
results, where VGN achieves higher IoU and recall across
the evaluated thresholds.

Overall, the CaT evaluation complements our existing
human pairwise traversability assessment by providing
dense, pixel-level evaluation against independently
annotated off-road data. The results demonstrate that
VGN achieves competitive zero-shot navigability prediction
on unseen environments without relying on
teacher-generated evaluation targets.

\section{Student Planning Representation Details}

\subsection{Student Architecture Details}

\vgnref{Table}{tab:student_arch} summarizes the architectural details of the proposed student planning representation pipeline, including the semantic distillation module, traversability prediction head, and goal-conditioned cost-to-go head.

\begin{table}[h]
\centering
\scriptsize
\renewcommand{\arraystretch}{0.9}
\caption{Architectural details of the student planning representation pipeline.}
\label{tab:student_arch}

\begin{tabular}{p{0.23\linewidth} p{0.28\linewidth} p{0.38\linewidth}}
\toprule
Module & Component & Configuration \\
\midrule

Encoder
& Visual backbone
& Frozen LoftUp with DINOv2-S \\

& Input resolution
& $224 \times 224$ \\

& Output feature dim.
& 384 \\

\midrule

Semantic Distillation
& Projection block
& Conv$1{\times}1$ + GN + GELU \\

& Residual refinement
& Conv$3{\times}3$ + Conv$1{\times}1$ \\

& MLP refinement
& Conv$1{\times}1$ + GELU + Conv$1{\times}1$ \\

& Projection dim.
& 256 \\

& Token pooling
& Masked average pooling \\

& Token attention
& 4-head cross-attention \\

& Token injection
& Additive masked injection \\

\midrule

Traversability Head
& Prediction head
& 1$\times$1 Conv $\rightarrow$ ReLU $\rightarrow$ 1$\times$1 Conv $\rightarrow$ ReLU $\rightarrow$ 1$\times$1 Conv \\

& Hidden channels
& $128 \rightarrow 64$ \\

& Output activation
& Sigmoid \\

\midrule

Cost-to-Go Head
& Cost encoder
& 3$\times$3 Conv + BN + GELU + residual conv \\

& Coordinate encoder
& 3$\times$3 Conv + BN + GELU \\

& Goal conditioning
& FiLM modulation \\

& Context refinement
& Lightweight cross-attention \\

& Cost fusion
& Gated traversability fusion \\

& Residual refinement
& ResidualConv $\times 2$ \\

& Prediction layer
& 1$\times$1 Conv + Sigmoid \\

\bottomrule
\end{tabular}
\end{table}
The semantic distillation module refines the frozen LoftUp feature representations through lightweight teacher-guided semantic alignment during training. While the grounded representation $F_{\mathrm{ground}}$ is used for semantic alignment, the projected representation $F_{\mathrm{proj}}$ is directly used for traversability prediction and subsequent cost-to-go prediction, receiving supervision from both task losses. During inference, the student uses only $F_{\mathrm{proj}}$ without requiring teacher supervision. \vgnref{Figure}{fig:tsne} visualizes the feature distributions of the raw LoftUp features, projected student features, and grounded representations using t-SNE. Compared with the raw LoftUp features, the projected and grounded representations exhibit more structured terrain-aware semantic grouping.

\begin{figure}[h]
\centering
\includegraphics[width=\columnwidth]{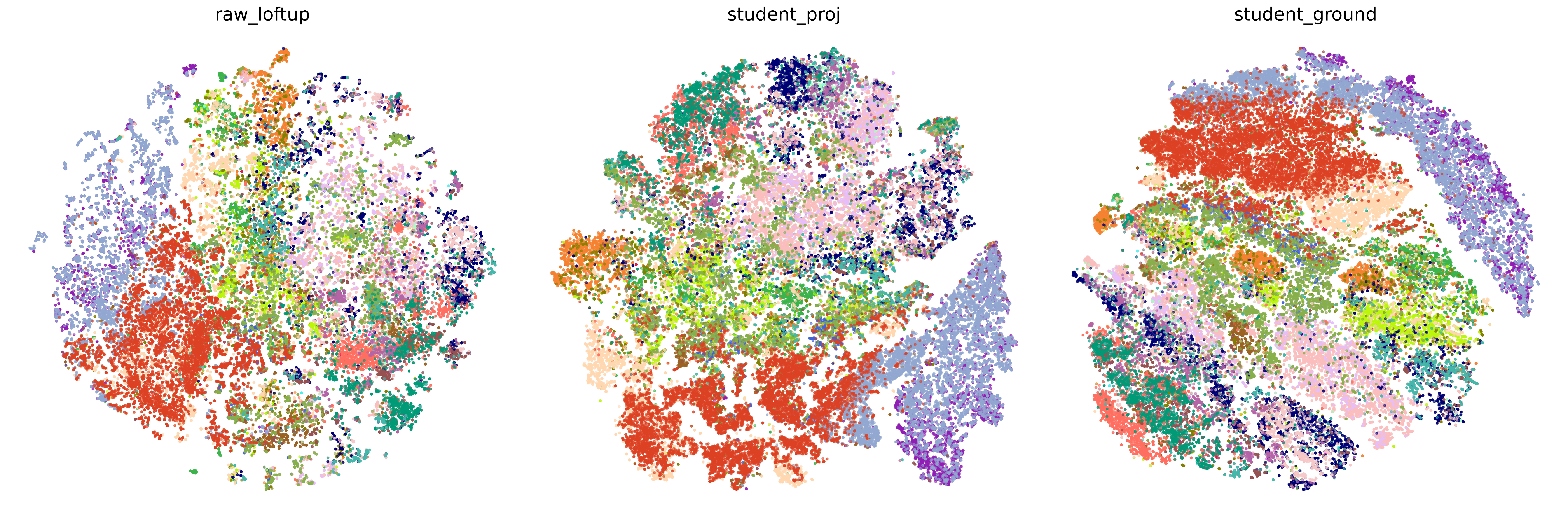}
\caption{t-SNE visualization of the feature representations before and after semantic distillation.}
\label{fig:tsne}
\end{figure}
Beyond semantic grounding, and the traversability map prediction, the proposed planning representation also produces explicitly goal-conditioned cost-to-go predictions. \vgnref{Figure}{fig:ctg_goal_conditioned} shows representative examples where different goal locations over the same traversability map generate different dense cost-to-go representations, demonstrating that the planning representation dynamically adapts according to the target goal location and surrounding traversability structure.
\begin{figure}[h]
\centering
\includegraphics[width=\textwidth]{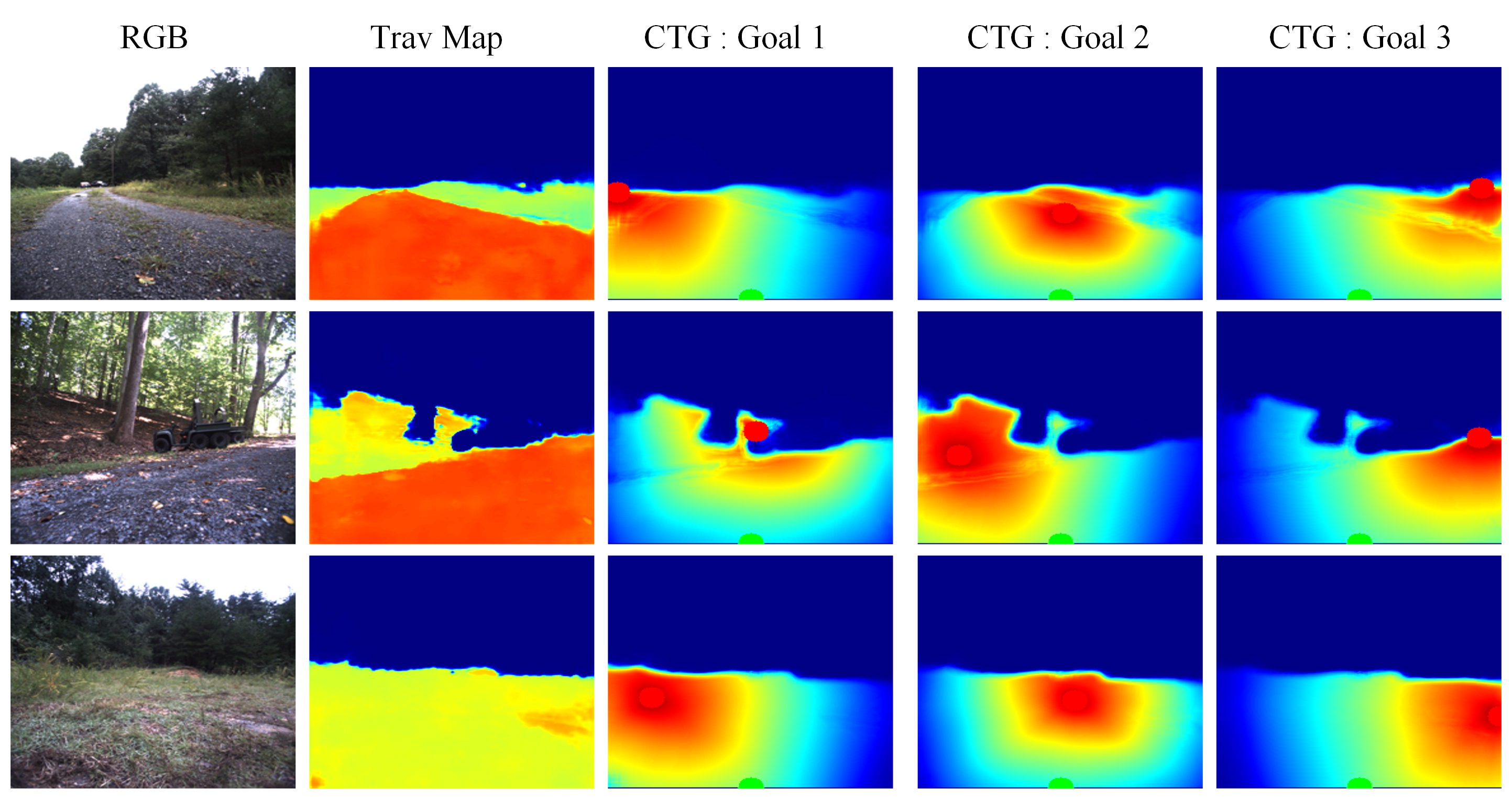}
\caption{Goal-conditioned cost-to-go prediction examples. Different goal locations over the same traversability map produce different dense cost-to-go representations, demonstrating adaptive goal-aware planning behavior. Red circles denote goal locations, while green circles denote the start location.}
\label{fig:ctg_goal_conditioned}
\vspace{-2em}
\end{figure}
\subsection{Training Details}

The proposed model is trained using PyTorch on a single NVIDIA H100 GPU. During training, the LoftUp encoder remains frozen, while the semantic distillation module, traversability prediction head, and goal-conditioned planning head are optimized jointly using AdamW. To ensure deterministic and reproducible validation, the teacher-generated traversability maps, sampled goals, and corresponding cost-to-go targets are precomputed and cached prior to validation. The model is trained for 40,000 iterations, after which additional training iterations provide only marginal performance improvements.

\begin{table}[h]
\centering
\caption{Training hyperparameters.}
\small
\begin{tabular}{lc}
\toprule
Parameter & Value \\
\midrule
Input resolution & $224 \times 224$ \\
Optimizer & AdamW \\
Learning rate & $1\times10^{-4}$ \\
Weight decay & $1\times10^{-4}$ \\
Batch size & 2 \\
Gradient clipping & 1.0 \\
Training iterations & 40k \\
Loss weights $(\lambda_1,\lambda_2)$ & $(0.5,0.35)$ \\
\bottomrule
\end{tabular}
\label{tab:train_details}
\end{table}

\section{Representation Learning Ablations}

We perform extensive ablation studies on the RUGD validation set to analyze the contribution of the proposed semantic distillation and goal-conditioned planning representation modules. Since the proposed framework jointly learns traversability-aware semantic representations and dense planning representations, the ablations primarily focus on the learned traversability representations and planning representations quality rather than downstream navigation performance.

We first analyze the contribution of the semantic distillation module by comparing the full model with a variant without semantic distillation. We then evaluate different backbone feature representations, including the utilized LoftUp features, DINO-only features, and a ResNet-based encoder. Next, we analyze the semantic distillation module through multiple token refinement and token injection variants, including removing cross-attention, using teacher-only or student-only refinement, and different token injection strategies. We additionally study the effect of simplifying the projection block through MLP and residual removal variants. Finally, we evaluate the contribution of the proposed goal-conditioned planning head through FiLM conditioning, cross-attention, and traversability fusion ablations.

For traversability prediction, we report mean absolute error (MAE), root mean squared error (RMSE), intersection-over-union at threshold 0.5 (IoU@0.5), and Kendall rank correlation. For the cost-to-go prediction, we additionally report RMSE, MAE, Pearson correlation between predicted and target cost-to-go maps, and gradient cosine similarity, which measures directional consistency between predicted and target planning gradients.

\begin{table*}[t]
\centering
\scriptsize
\setlength{\tabcolsep}{3pt}
\caption{Representation learning ablation studies for semantic distillation and goal-conditioned planning. Lower is better for $\downarrow$ metrics, while higher is better for $\uparrow$ metrics. Best and second-best results are highlighted within each ablation group.}
\resizebox{\textwidth}{!}{
\begin{tabular}{lcccc|cccc}
\toprule

& \multicolumn{4}{c|}{\textbf{Traversability Metrics}}
& \multicolumn{4}{c}{\textbf{Planning Metrics}} \\

\cmidrule(r){2-5}
\cmidrule(l){6-9}

Model
& MAE$\downarrow$
& RMSE$\downarrow$
& IoU@0.5$\uparrow$
& Kendall$\uparrow$
& RMSE$\downarrow$
& MAE$\downarrow$
& Corr$\uparrow$
& GradCos$\uparrow$

\\
\midrule

\multicolumn{9}{c}{\textbf{Semantic Distillation}} \\
\midrule

W Distillation
& \textbf{0.0374}
& \textbf{0.0909}
& \textbf{0.9336}
& \textbf{0.9606}
& \textbf{0.1008}
& \textbf{0.0380}
& \textbf{0.9523}
& \underline{0.3653}

\\

W/O Distillation
& \underline{0.0391}
& \underline{0.0959}
& \underline{0.9261}
& \underline{0.9580}
& \underline{0.1014}
& \underline{0.0387}
& \underline{0.9351}
& \textbf{0.3666}

\\

\midrule
\multicolumn{9}{c}{\textbf{Backbone Study}} \\
\midrule

LoftUp
& \textbf{0.0374}
& \textbf{0.0909}
& \textbf{0.9336}
& \textbf{0.9606}
& \textbf{0.1008}
& \textbf{0.0380}
& \textbf{0.9523}
& \underline{0.3653}
\\

DINO Only
& \underline{0.0396}
& \underline{0.1010}
& \underline{0.9234}
& \underline{0.9543}
& \underline{0.1031}
& \underline{0.0386}
& \underline{0.9318}
& \textbf{0.3655}

\\

ResNet
& 0.0448
& 0.1140
& 0.9125
& 0.9404
& 0.1118
& 0.0423
& 0.9239
& 0.3720

\\

\midrule
\multicolumn{9}{c}{\textbf{Semantic Distillation Ablations}} \\
\midrule

W/o Cross (Teacher Only)
& 0.0390
& 0.0948
& 0.9313
& \underline{0.9594}
& 0.1014
& 0.0394
& 0.9353
& 0.3662

\\

w/o Cross (Student Only)
& 0.0381
& 0.0960
& \textbf{0.9348}
& 0.9563
& \underline{0.1011}
& 0.0380
& \underline{0.9360}
& \textbf{0.3695}

\\

Injection (Replace)
& \textbf{0.0368}
& \textbf{0.0943}
& 0.9330
& \textbf{0.9596}
& \textbf{0.1006}
& \textbf{0.0372}
& \textbf{0.9363}
& 0.3628

\\

No Injection
& 0.0387
& 0.0974
& \textbf{0.9348}
& 0.9548
& 0.1012
& \underline{0.0377}
& 0.9343
& \underline{0.3667}

\\

Injection (Gating)
& \underline{0.0369}
& \underline{0.0946}
& \underline{0.9332}
& 0.9592
& 0.1012
& \underline{0.0377}
& 0.9351
& 0.3650

\\

\midrule
\multicolumn{9}{c}{\textbf{Projection Block Ablations}} \\
\midrule

Proj (w/o MLP)
& \underline{0.0375}
& \textbf{0.0941}
& \textbf{0.9322}
& \textbf{0.9598}
& \textbf{0.1006}
& 0.0382
& \underline{0.9356}
& \underline{0.3627}

\\

Proj (Identity Only)
& 0.0379
& \underline{0.0943}
& \underline{0.9290}
& \underline{0.9595}
& \underline{0.1008}
& \underline{0.0379}
& \textbf{0.9377}
& \textbf{0.3646}

\\

Proj (Without Residual)
& \textbf{0.0369}
& \underline{0.0943}
& \textbf{0.9322}
& \textbf{0.9598}
& \underline{0.1008}
& \textbf{0.0374}
& 0.9355
& 0.3610

\\

\midrule
\multicolumn{9}{c}{\textbf{Goal-Conditioned Planning Head Ablations}} \\
\midrule

No FiLM
& \textbf{0.0377}
& \textbf{0.0959}
& 0.9334
& \textbf{0.9581}
& \textbf{0.1007}
& \underline{0.0381}
& \textbf{0.9367}
& \textbf{0.3635}

\\

No Cross Attention
& 0.0387
& \underline{0.0966}
& \underline{0.9341}
& \underline{0.9557}
& 0.1009
& 0.0388
& \underline{0.9361}
& \underline{0.3652}

\\

No Traversability Fusion
& \underline{0.0382}
& 0.0969
& \textbf{0.9351}
& 0.9555
& \underline{0.1008}
& \textbf{0.0374}
& 0.9360
& 0.3655

\\

\bottomrule
\end{tabular}
}
\label{tab:ablation}
\vspace{-3em}
\end{table*}

The semantic distillation study shows that incorporating semantic distillation improves most traversability and cost-to-go prediction metrics, supporting the effectiveness of teacher-guided semantic grounding. The backbone study further demonstrates that the LoftUp representation performs favorably compared to DINO-only and ResNet-based features across most traversability and planning metrics, highlighting the benefits of high-resolution visual representations for dense prediction.

The semantic distillation ablations further examine the effects of teacher-guided refinement and token reinjection. The full configuration achieves favorable traversability RMSE, Kendall correlation, and cost-to-go correlation, while certain alternatives, including student-only refinement and different token injection strategies, perform slightly better on individual metrics. These results suggest that the proposed semantic refinement process provides a competitive balance across traversability and planning representation quality, although improvements are not uniform across all metrics.

Similarly, the projection block ablations show relatively small performance differences across architectural simplifications. Some lightweight variants achieve comparable or marginally better results on individual metrics, suggesting that the overall representation learning performance is not strongly dependent on a particular projection block configuration.

Finally, the goal-conditioned planning head ablations show that removing FiLM conditioning, cross-attention, or traversability fusion affects the learned cost-to-go representation. While the full configuration achieves higher cost-to-go correlation than the evaluated variants, differences in other planning metrics are relatively small, with some ablated variants performing slightly better. These findings indicate that the components influence different aspects of the learned representation rather than consistently improving every metric.

Overall, we retain the full configuration for its favorable performance across several traversability and planning metrics, while acknowledging that individual ablations exhibit metric-specific trade-offs. As these results are based on single training runs, small numerical differences should not be interpreted as statistically significant improvements.

\section{Goal Projection and Navigation Towards the Goal}
\label{gpn}

Given a global 3D point goal $g_t=(x_g,y_g,z_g)$ defined in the map frame, we obtain its image-space projection using the current robot pose $(x_r,y_r,\psi_t)$ provided by an external localization system. We first transform the goal into robot-relative forward and lateral coordinates:
\begin{equation}
\begin{aligned}
f_t &= \cos\psi_t(x_g-x_r)+\sin\psi_t(y_g-y_r),\\
\ell_t &= -\sin\psi_t(x_g-x_r)+\cos\psi_t(y_g-y_r),
\end{aligned}
\end{equation}
where $\psi_t$ denotes the robot heading. Under a locally planar ground assumption and a level-camera projection model, the goal is projected into the camera image as
\begin{equation}
u_t = f_x\frac{-\ell_t}{d_t}+c_x,\qquad
v_t = f_y\frac{h_c}{d_t}+c_y,
\end{equation}
where $d_t=\max(f_t,0.1)$ prevents division by near-zero forward distances, $h_c$ is the camera height, and $(f_x,f_y,c_x,c_y)$ are the camera intrinsic parameters. The vertical coordinate $z_g$ is not explicitly used under this ground-plane approximation. The projected coordinates are subsequently scaled to the planning-image resolution.

Since the global destination may lie outside the current camera field of view, we apply explicit rules to obtain a bounded image-space target. For goals in front of the robot ($f_t>0.05$ m), projected coordinates outside the planning image are clipped to an interior margin of eight pixels. When the goal lies behind or approximately beside the robot ($f_t\leq0.05$ m), we instead select a lateral image-space target at mid-image height, on the left or right side according to the sign of $\ell_t$, encouraging the robot to turn toward the global goal. These bounded targets serve as local planning references rather than explicit 3D waypoints and do not require the global destination to be directly visible. Due to perspective projection, limited scene visibility, and the simplified ground-plane assumption, the projected target may initially overlap with foreground obstacles or visually non-traversable regions, even when the global destination itself is reachable. Since the projection does not explicitly account for obstacle geometry or depth discontinuities, distant targets may project onto structures such as trees, poles, vegetation, or scene boundaries, as illustrated in \vgnref{Figure}{limitation}.

\begin{figure}[t]
    \centering
    \vspace{-1em}
    \includegraphics[width=\linewidth]{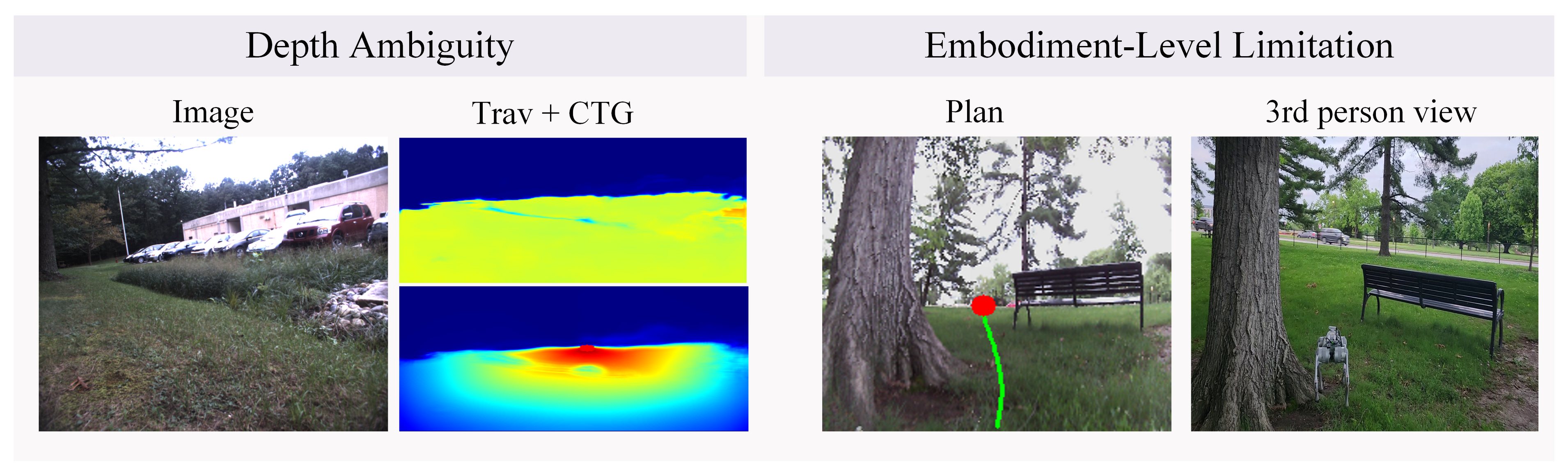}
    \vspace{-1em}
    \caption{\small Representative limitations.}
    \label{limitation}
\end{figure}
To handle such cases, we verify the projected target using the predicted traversability map $T_t$. If the target has a traversability score below $0.45$, we shift it to the nearest pixel satisfying $T_t\geq0.45$, measured by Euclidean distance in image space. Otherwise, the original target is retained. If no feasible pixel exists, local path planning is skipped for the current frame. The resulting corrected target $\bar{g}_t$ is subsequently used for goal-conditioned cost-to-go prediction and downstream planning, allowing the robot to plan toward a nearby traversable region rather than directly toward the projected obstacle. As the robot navigates around foreground obstacles, its pose and heading relative to the global destination continuously change. Consequently, the global goal is reprojected at each planning step, and the corresponding image-space target is updated according to the current view and predicted traversability. This repeated projection and correction allow the robot to progressively reorient toward the global destination after locally avoiding obstacles, even when the initial projection overlaps with a non-traversable region. The resulting receding-horizon navigation behavior is illustrated in \vgnref{Figure}{gp} and is employed in both simulation and real-robot deployment.

\begin{figure}[t]
    \centering
    \includegraphics[width=\linewidth]{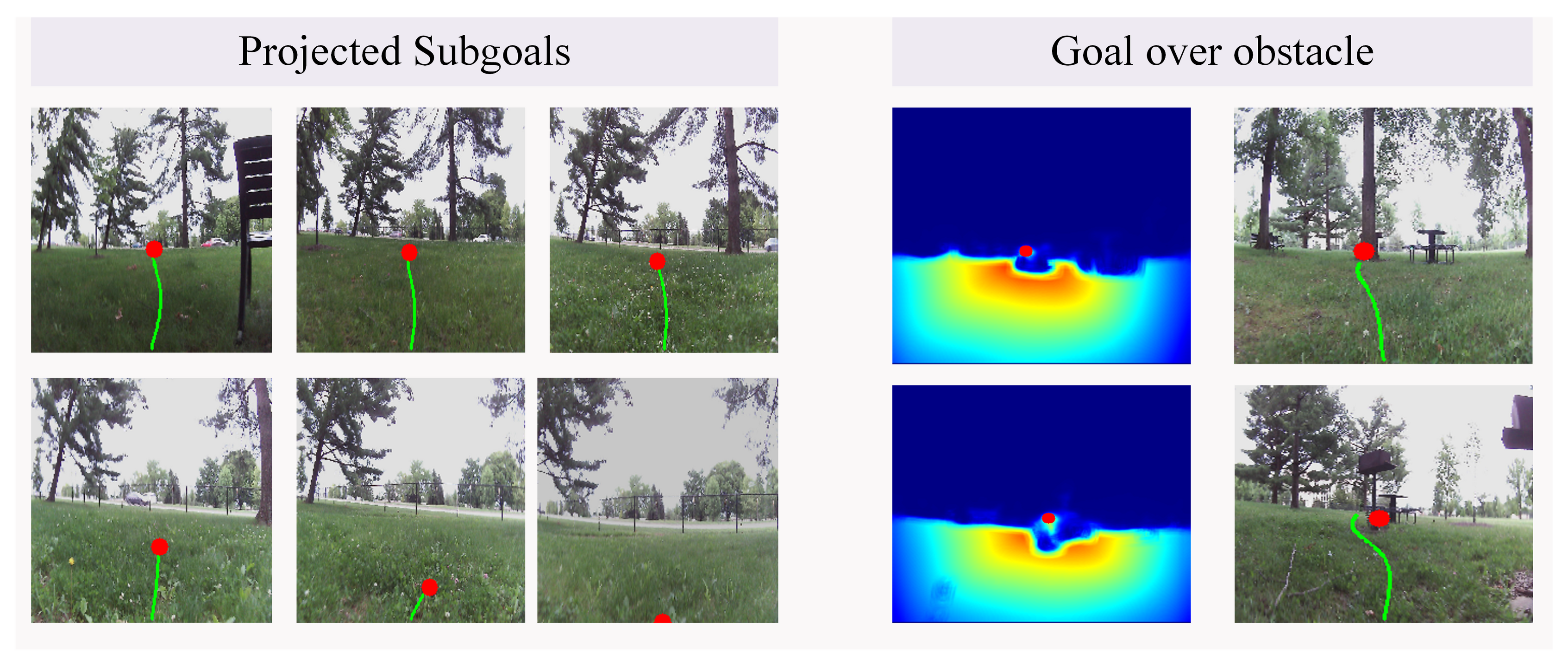}
    \vspace{-2em}
    \caption{\small
    Projected image-space goal behavior during real-world deployment.
    Left: bounded image-space targets progressively shift as the robot navigates toward a distant global destination.
    Right: projected targets may initially overlap with non-traversable regions due to perspective projection and limited scene visibility; traversability-based correction selects a nearby feasible image-space target for local planning.
    }
    \label{gp}
\end{figure}

\section{Value-Guided Navigation Details}
\label{app:planning_control}

\subsection{CTG-Augmented Graph-Search Planner}
\label{app:graph_planner}

The graph-based planner operates directly over an 8-connected image-space
grid. The robot start location \(s_0\) is initialized at the bottom-center of
the image, while the projected point goal \(\bar{g}_t\) defines the target
location. The predicted traversability map \(T_t\) determines the feasible
search region, with pixels below the traversability threshold treated as
non-traversable.

For two neighboring pixels \(u\) and \(v\), the geometric transition cost is
defined as
\begin{equation}
d(u,v)
=
\begin{cases}
1, & \text{for horizontal or vertical transitions},\\
\sqrt{2}, & \text{for diagonal transitions}.
\end{cases}
\label{eq:graph_step_cost}
\end{equation}
In addition to the geometric transition cost, the planner incorporates the
predicted cost-to-go \(V_t\), an obstacle-clearance cost
\(C_t^{\mathrm{clr}}\), and a temporal path-consistency cost
\(C_t^{\mathrm{temp}}\). The resulting transition cost is
\begin{equation}
c_t(u,v)
=
d(u,v)
+
\lambda_V V_t(v)
+
\lambda_C C_t^{\mathrm{clr}}(v)
+
\lambda_P C_t^{\mathrm{temp}}(v),
\label{eq:graph_transition_cost}
\end{equation}
where \(\lambda_V\), \(\lambda_C\), and \(\lambda_P\) control the relative
contributions of the corresponding terms. The clearance cost is obtained
from the distance to the nearest non-traversable region, assigning larger
costs to pixels closer to obstacles. The temporal consistency term is
constructed from the previous planned path and penalizes large deviations
from the preceding image-space route.

The accumulated route cost for reaching a neighboring pixel \(v\) from
\(u\) is updated as
\begin{equation}
G(v)
=
G(u)+c_t(u,v).
\label{eq:graph_accumulated_cost}
\end{equation}
For goal-directed search, nodes are prioritized according to
\begin{equation}
F(v)
=
G(v)
+
\lambda_H
\left\|v-\bar{g}_t\right\|_2,
\label{eq:graph_priority}
\end{equation}
where the second term provides Euclidean goal guidance. Setting
\(\lambda_H=0\) removes this guidance and yields the heuristic-free
graph-search variant used in our planner analysis.

\vgnref{Algorithm}{alg:ctg_guided_planner} summarizes the complete graph-based
planning procedure.

\begin{algorithm}[h]
\caption{Graph-Based Cost-to-Go-Guided Image-Space Planning}
\label{alg:ctg_guided_planner}
\begin{algorithmic}[1]

\State \textbf{Input:}
\(T_t,V_t,s_0,\bar{g}_t,\mathcal{P}_{t-1}\)

\State Construct the feasible 8-connected image-space graph from \(T_t\)
\State Compute \(C_t^{\mathrm{clr}}\) and \(C_t^{\mathrm{temp}}\)
\State Initialize \(G(x)\leftarrow\infty\) for all feasible pixels \(x\)
\State \(G(s_0)\leftarrow 0\)
\State \(F(s_0)\leftarrow
\lambda_H\|s_0-\bar{g}_t\|_2\)
\State Initialize the graph-search queue with \(s_0\)

\While{queue is not empty}

    \State Pop \(u\) with minimum \(F(u)\)

    \If{\(u=\bar{g}_t\)}
        \State \textbf{break}
    \EndIf

    \For{each feasible 8-connected neighbor \(v\) of \(u\)}

        \State
        \(\widetilde{G}(v)
        \leftarrow
        G(u)+c_t(u,v)\)

        \If{\(\widetilde{G}(v)<G(v)\)}

            \State \(G(v)\leftarrow\widetilde{G}(v)\)
            \State \(\pi(v)\leftarrow u\)

            \State
            \(F(v)\leftarrow
            G(v)+
            \lambda_H\|v-\bar{g}_t\|_2\)

            \State Insert or update \(v\) in the queue

        \EndIf
    \EndFor
\EndWhile

\State Reconstruct the path using predecessor map \(\pi\)
\State Apply local path smoothing
\State \Return \(\mathcal{P}_t\)

\end{algorithmic}
\end{algorithm}

If the exact projected goal cannot be reached because of blocked or disconnected navigable regions, the planner selects the reachable endpoint with the smallest image-space distance to the requested goal, using the predicted cost-to-go to resolve equally distant candidates. The reconstructed waypoint
sequence is subsequently smoothed before being passed to the shared
closed-loop controller.

\subsection{CTG-Based Graph-Search Planner}
\label{app:ctg_graph_planner}

Unlike the CTG-augmented graph-search planner described in
\vgnref{Appendix}{app:graph_planner}, this variant directly uses
the CTG-derived spatial cost as the primary planning objective.
It operates over an 8-connected image-space graph without
hard traversability masking, allowing all pixels to remain
searchable while discouraging obstacle traversal through
the traversability-derived clearance cost.

The spatial cost field is constructed as
\begin{equation}
J_t(x)
=
\lambda_V \widetilde{V}_t(x)
+
\lambda_C C_t^{\mathrm{clr}}(x),
\label{eq:ctg_graph_field}
\end{equation}
where \(\widetilde{V}_t\) is the Gaussian-smoothed CTG
prediction and \(C_t^{\mathrm{clr}}\) denotes the
obstacle-clearance cost. This is the same spatial cost
field used by the direct gradient rollout planner.

For neighboring pixels \(u\) and \(v\), the
transition cost is defined as
\begin{equation}
c_t^{\mathrm{CTG}}(u,v)
=
d(u,v)\left[J_t(v)+\epsilon\right],
\label{eq:ctg_graph_edge_cost}
\end{equation}
where \(d(u,v)\) is the geometric step length defined in
Eq.~\ref{eq:graph_step_cost}, and \(\epsilon=0.01\)
ensures a positive transition cost.

The planner accumulates these transition costs along
candidate paths and selects the minimum-cost route from
the robot's image-space start location to the projected
goal. The resulting path is resampled at fixed spatial
intervals before being passed to the shared smoothing
and closed-loop control pipeline.

Unlike the CTG-augmented graph-search planner, this
formulation does not incorporate additional temporal
consistency costs or a goal-distance heuristic, allowing
the CTG-derived spatial cost to directly guide path
selection.

\subsection{Gradient-Based Rollout Planner}
\label{app:gradient_rollout}

The gradient-based rollout planner directly follows the local descent
direction of the learned planning representation without constructing an
explicit search graph or sampling multiple candidate trajectories. As in the
graph-based formulation, the predicted traversability map \(T_t\) defines
hard obstacles and is additionally used to construct the obstacle-clearance
cost \(C_t^{\mathrm{clr}}\).

Prior to gradient computation, the learned cost-to-go representation is
lightly smoothed to reduce local prediction noise. We denote the resulting
cost-to-go field as \(\widetilde{V}_t\). The continuous planning potential is
then defined as
\begin{equation}
\Phi_t^{\mathrm{grad}}(x)
=
\lambda_V \widetilde{V}_t(x)
+
\lambda_C C_t^{\mathrm{clr}}(x),
\label{eq:gradient_potential}
\end{equation}
where \(\lambda_V\) and \(\lambda_C\) control the contributions of the
learned cost-to-go and obstacle-clearance terms, respectively.

Starting from the bottom-center image location \(p_0=s_0\), the planner
computes the normalized negative gradient of the planning potential,
\begin{equation}
d_k
=
-
\frac{
\nabla \Phi_t^{\mathrm{grad}}(p_k)
}{
\left\|
\nabla \Phi_t^{\mathrm{grad}}(p_k)
\right\|_2
},
\label{eq:gradient_direction}
\end{equation}
which provides the local direction of decreasing predicted navigation cost.
To reduce abrupt directional changes between consecutive rollout steps, a
small momentum term is applied:
\begin{equation}
\hat{d}_k
=
\operatorname{norm}
\left(
(1-\mu)d_k
+
\mu \hat{d}_{k-1}
\right),
\label{eq:gradient_momentum}
\end{equation}
where \(\mu\) denotes the momentum coefficient and
\(\operatorname{norm}(\cdot)\) denotes unit normalization. The next rollout
point is then obtained using a fixed image-space step size \(\eta\):
\begin{equation}
p_{k+1}
=
p_k+\eta\hat{d}_k.
\label{eq:gradient_update}
\end{equation}

A rollout step is accepted only if the resulting point remains inside the
image and does not enter a hard obstacle defined by \(T_t\). The rollout
terminates when the projected goal is reached, the gradient becomes
degenerate, no meaningful reduction in planning cost is observed, the
trajectory repeatedly revisits the same region, or the maximum rollout
length is reached. If the exact goal is not reached, the planner retains the
useful prefix ending at the lowest-cost point encountered during the
rollout. The resulting waypoint sequence is subsequently smoothed before
being passed to the shared closed-loop controller.

\vgnref{Algorithm}{alg:gradient_rollout} summarizes the procedure.

\begin{algorithm}[h]
\caption{Gradient-Based Cost-to-Go Rollout}
\label{alg:gradient_rollout}
\begin{algorithmic}[1]

\State \textbf{Input:} \(T_t,V_t,s_0,\bar{g}_t\)

\State Construct hard-obstacle mask from \(T_t\)
\State Compute obstacle-clearance cost \(C_t^{\mathrm{clr}}\)
\State Smooth \(V_t\) to obtain \(\widetilde{V}_t\)

\State
\(\Phi_t^{\mathrm{grad}}
\leftarrow
\lambda_V \widetilde{V}_t
+
\lambda_C C_t^{\mathrm{clr}}\)

\State Compute
\(\nabla \Phi_t^{\mathrm{grad}}\)

\State \(p_0 \leftarrow s_0\)
\State Initialize path \(\mathcal{P}_t \leftarrow \{p_0\}\)

\For{\(k=0,\ldots,K-1\)}

    \If{\(\|p_k-\bar{g}_t\|_2 \leq \epsilon_g\)}
        \State Append \(\bar{g}_t\) and \textbf{break}
    \EndIf

    \State
    \(d_k \leftarrow
    -\nabla\Phi_t^{\mathrm{grad}}(p_k)/
    \|\nabla\Phi_t^{\mathrm{grad}}(p_k)\|_2\)

    \If{gradient magnitude is too small}
        \State \textbf{break}
    \EndIf

    \State
    \(\hat{d}_k
    \leftarrow
    \operatorname{norm}
    ((1-\mu)d_k+\mu\hat{d}_{k-1})\)

    \State
    \(p_{k+1}\leftarrow p_k+\eta\hat{d}_k\)

    \If{\(p_{k+1}\) is outside the image or lies on an obstacle}
        \State \textbf{break}
    \EndIf

    \State Append \(p_{k+1}\) to \(\mathcal{P}_t\)

    \If{no sufficient cost decrease or repeated revisiting is detected}
        \State \textbf{break}
    \EndIf

\EndFor

\State Retain the lowest-cost valid rollout prefix if the goal is not reached
\State Smooth the resulting path
\State \Return \(\mathcal{P}_t\)

\end{algorithmic}
\end{algorithm}

\subsection{Gradient-Guided Sampling Planner}
\label{app:gradient_sampling}

The gradient-guided sampling planner combines the local directional
information contained in the learned cost-to-go representation with
short-horizon trajectory sampling. Unlike the graph-based planner, it does
not construct an explicit search graph. Unlike direct gradient rollout, it
does not commit to a single local descent direction. Instead, multiple
candidate rollouts are evaluated around the local cost-to-go gradient at
each planning step.

The learned cost-to-go map is first lightly smoothed to stabilize its spatial
gradient. At the current image-space location \(p_k\), the nominal descent
direction is computed as
\begin{equation}
d_k
=
-
\frac{
\nabla \widetilde{V}_t(p_k)
}{
\left\|
\nabla \widetilde{V}_t(p_k)
\right\|_2
},
\label{eq:sampling_gradient}
\end{equation}
where \(\widetilde{V}_t\) denotes the smoothed cost-to-go representation.
A set of \(K\) angular offsets
\(\{\theta_i\}_{i=1}^{K}\) is then uniformly sampled within a symmetric
angular range around \(d_k\).

Each angular offset defines a short candidate rollout. Starting from
\(q_0^i=p_k\), the local CTG descent direction is recomputed at every preview
step and rotated by \(\theta_i\):
\begin{equation}
q_{h+1}^{i}
=
q_h^{i}
+
\eta_s
R(\theta_i)
\left(
-
\frac{
\nabla \widetilde{V}_t(q_h^i)
}{
\left\|
\nabla \widetilde{V}_t(q_h^i)
\right\|_2
}
\right),
\label{eq:sampling_rollout}
\end{equation}
where \(R(\theta_i)\) denotes a 2-D rotation and \(\eta_s\) is the preview
step size. Candidate rollouts that leave the image or intersect a hard
obstacle defined by \(T_t\) are discarded.

For each valid candidate, the rollout score is computed as
\begin{equation}
J_i
=
\lambda_V
\frac{1}{H}
\sum_{h=1}^{H}
\widetilde{V}_t(q_h^i)
+
\lambda_C
\frac{1}{H}
\sum_{h=1}^{H}
C_t^{\mathrm{clr}}(q_h^i),
\label{eq:sampling_score}
\end{equation}
where \(H\) is the sampling horizon. We use
\(\lambda_V=3\) and \(\lambda_C=4\). Since all candidate rollouts use the
same number of fixed-length preview steps, the geometric transition cost is
constant across candidates and therefore does not affect their ranking.

The candidate with the lowest score is selected, but only its first
direction is executed:
\begin{equation}
p_{k+1}
=
p_k+\eta\,d_k^{*},
\qquad
i^{*}=\arg\min_i J_i,
\label{eq:sampling_execution}
\end{equation}
where \(d_k^{*}\) is the first-step direction of the winning rollout and
\(\eta\) is the executed step size. The sampling process is then repeated
from \(p_{k+1}\), yielding a receding-horizon image-space path toward the
projected goal.

\vgnref{Algorithm}{alg:gradient_sampling} summarizes the procedure.

\begin{algorithm}[h]
\caption{Gradient-Guided Cost-to-Go Sampling}
\label{alg:gradient_sampling}
\begin{algorithmic}[1]

\State \textbf{Input:} \(T_t,V_t,s_0,\bar{g}_t\)

\State Construct hard-obstacle mask from \(T_t\)
\State Compute clearance cost \(C_t^{\mathrm{clr}}\)
\State Smooth \(V_t\) to obtain \(\widetilde{V}_t\)
\State Compute \(\nabla\widetilde{V}_t\)

\State \(p_0\leftarrow s_0\)
\State Initialize path \(\mathcal{P}_t\leftarrow\{p_0\}\)

\For{\(k=0,\ldots,K_{\max}-1\)}

    \If{\(\|p_k-\bar{g}_t\|_2\leq\epsilon_g\)}
        \State Append \(\bar{g}_t\) and \textbf{break}
    \EndIf

    \State Compute local descent direction
    \(d_k\leftarrow-\nabla\widetilde{V}_t(p_k)/
    \|\nabla\widetilde{V}_t(p_k)\|_2\)

    \State Generate angular offsets
    \(\{\theta_i\}_{i=1}^{K}\) around \(d_k\)

    \For{each offset \(\theta_i\)}
        \State Initialize candidate \(q_0^i\leftarrow p_k\)

        \For{\(h=0,\ldots,H-1\)}
            \State Recompute local CTG descent direction at \(q_h^i\)
            \State Rotate direction by \(\theta_i\)
            \State Roll out one preview step to \(q_{h+1}^i\)

            \If{candidate leaves image or intersects an obstacle}
                \State Mark candidate invalid and \textbf{break}
            \EndIf
        \EndFor

        \If{candidate is valid}
            \State Compute
            \(J_i
            =
            \lambda_V\overline{V}_i
            +
            \lambda_C\overline{C}^{\mathrm{clr}}_i\)
        \EndIf
    \EndFor

    \State \(i^{*}\leftarrow\arg\min_i J_i\)

    \If{no valid candidate exists}
        \State \textbf{break}
    \EndIf

    \State Execute only the first step of candidate \(i^{*}\)
    \State Append the new waypoint to \(\mathcal{P}_t\)

    \If{stalling or repeated revisiting is detected}
        \State \textbf{break}
    \EndIf

\EndFor

\State Retain the valid rollout prefix if the goal is not reached
\State Smooth the resulting path
\State \Return \(\mathcal{P}_t\)

\end{algorithmic}
\end{algorithm}

Given a planned path of \(N\) image-space points, the look-ahead index is selected as
\begin{equation}
k_{\mathrm{look}}
=
\min
\left(
\max
\left(
10,
\left\lfloor \frac{N}{4} \right\rfloor
\right),
N-1
\right),
\end{equation}
and the corresponding image-space waypoint is passed to the downstream controller. This intermediate path target preserves the local structure of the planned route while providing smoother closed-loop tracking than directly steering toward the terminal image-space goal.

\subsection{Image-Space Tracking Controller}
\label{app:image_space_controller}

The selected look-ahead waypoint is converted into linear and angular velocity commands using a lightweight image-based  controller. Let \(q_t=(x_t,y_t)\) denote the target pixel and \(W\) denote the image width. During nominal navigation, the horizontal image-space tracking error relative to the image center is computed as
\begin{equation}
e_x
=
\frac{x_t-W/2}{W/2}.
\end{equation}
A small steering deadband is applied around the image center to suppress oscillatory heading corrections caused by minor frame-to-frame variations in the predicted target. The commanded angular velocity is computed using proportional image-space steering:
\begin{equation}
\omega_t =
\begin{cases}
0, & |e_x| < \delta_e,\\[2mm]
\operatorname{clip}
\left(
-k_{\omega}e_x,
-\omega_{\max},
\omega_{\max}
\right),
& \text{otherwise},
\end{cases}
\end{equation}
where \(k_{\omega}\) denotes the steering gain and \(\delta_e\) is the image-space deadband.

The forward velocity is adaptively reduced as the steering magnitude increases according to
\begin{equation}
v_t
=
\operatorname{clip}
\left(
v_{\max}
\left[
1-
\min
\left(
\alpha_v |e_x|,
\rho_v
\right)
\right],
0,
v_{\max}
\right),
\end{equation}
where \(v_{\max}\) denotes the maximum nominal forward velocity, \(\alpha_v\) controls the steering-dependent velocity reduction, and \(\rho_v\) limits the maximum reduction. This formulation allows the robot to maintain higher forward velocity when the selected waypoint lies near the image center while slowing down during larger steering corrections.

The global robot pose is not used for nominal image-space path tracking and is instead used for goal-distance monitoring and near-goal stabilization. When the robot enters a \(1.0\,\mathrm{m}\) neighborhood of the global target, the controller switches from image-space tracking to direct goal-heading stabilization. Given the robot position \((x_r,y_r)\), yaw \(\theta_r\), and global target \((x_g,y_g)\), the desired heading is computed as
\begin{equation}
\theta_g
=
\operatorname{atan2}
\left(
y_g-y_r,
x_g-x_r
\right),
\end{equation}
with the wrapped heading error
\begin{equation}
e_{\theta}
=
\operatorname{wrap}
\left(
\theta_g-\theta_r
\right).
\end{equation}
The near-goal angular and linear velocity commands are then computed as
\begin{equation}
\omega_t
=
\operatorname{clip}
\left(
k_{\theta}e_{\theta},
-1,
1
\right),
\end{equation}
and
\begin{equation}
v_t
=
\operatorname{clip}
\left(
k_d d_g,
0,
v_{\mathrm{near}}
\right),
\end{equation}
where \(d_g\) denotes the Euclidean distance to the global target.

Once the robot reaches the final stopping threshold, a short low-speed reverse command is applied before repeatedly publishing zero-velocity commands to improve stopping stability. The controller additionally monitors the freshness of the image-space target and stops the robot whenever a valid target has not been received within the predefined timeout. \vgnref{Table}{tab:planner_controller_params} summarizes the primary planning and control parameters used during deployment.

\begin{table}[t]
\centering
\caption{Planner and controller parameters used during deployment.}
\label{tab:planner_controller_params}
\small
\begin{tabular}{lc}
\toprule
Parameter & Value \\
\midrule
Planner search resolution (Simulation)  & $224 \times 224$ \\
Planner search resolution (Real)  & $64 \times 64$ \\
Planner connectivity & 8-connected \\
Planner traversability threshold & $0.40$ \\
Projected-goal feasibility threshold & $0.45$ \\
Cost-to-go weight $\lambda_V$ & $3.0$ \\
Clearance weight $\lambda_C$ & $4.0$ \\
Temporal consistency weight $\lambda_P$ & $0.2$ \\
Clearance radius & $25$ pixels \\
Temporal corridor radius & $30$ pixels \\
Path smoothing iterations & $50$ \\
\midrule
Maximum linear velocity $v_{\max}$ & $0.6$ m/s \\
Angular steering gain $k_{\omega}$ & $0.8$ \\
Angular velocity range & $[-1.0,1.0]$ rad/s \\
Steering deadband $\delta_e$ & $0.05$ \\
Velocity scaling factor $\alpha_v$ & $1.5$ \\
Maximum velocity reduction $\rho_v$ & $0.9$ \\
Near-goal threshold & $1.0$ m \\
Near-goal angular gain $k_{\theta}$ & $1.2$ \\
Near-goal distance gain $k_d$ & $0.4$ \\
Maximum near-goal velocity $v_{\mathrm{near}}$ & $0.3$ m/s \\
Final stopping threshold & $0.5$ m \\
Target timeout & $0.4$ s \\
Control frequency & $20$ Hz \\
\bottomrule
\end{tabular}
\end{table}

\section{Metric Definition for Evaluating Navigation}
\subsection{Open-loop Planning Metric Definitions}
We evaluate open-loop planning quality in image space by comparing the predicted path $s_{1:N}$ generated from the student-predicted dense cost-to-go representation against the reference path $s^{\ast}_{1:M}$ generated from the teacher-generated reference cost-to-go representation under the identical planning setup. Specifically, both paths are obtained using the same value-guided planner to isolate the effect of the learned planning representations.

\paragraph{Path Efficiency:}
\
Path efficiency measures how closely the predicted path length matches the teacher reference path length under successful goal reaching:
\[
\mathrm{PE} =
\mathbb{I}(e_{\mathrm{end}} < \delta)
\frac{L(s^{\ast}_{1:M})}
{\max(L(s^{\ast}_{1:M}), L(s_{1:N}))},
\]
where $L(\cdot)$ denotes path length, $e_{\mathrm{end}}$ is the endpoint error, and $\delta$ is the success threshold. In our evaluation, a predicted path is considered successful if the final endpoint error is below $\delta=10$ pixels. Higher path efficiency values indicate paths that are both successful and closer in length to the teacher reference path.

\paragraph{Endpoint Error:}
Endpoint error measures the Euclidean distance between the final point of the predicted path and the final point of the teacher reference path:
\[
e_{\mathrm{end}} =
\left\|
s_{N}
-
s^{\ast}_{M}
\right\|_2 .
\]

\paragraph{Path Deviation:}
Path deviation measures the average point-wise distance between the predicted and reference paths after truncating both paths to the same minimum length:
\[
D_{\mathrm{path}} =
\frac{1}{K}
\sum_{i=1}^{K}
\left\|
s_i
-
s_i^{\ast}
\right\|_2,
\quad
K=\min(N,M).
\]

\paragraph{Path Smoothness:}
Path smoothness is computed as the mean angular change between consecutive path segments:
\[
S =
\frac{1}{N-2}
\sum_{i=2}^{N-1}
\cos^{-1}
\left(
\frac{
(s_i-s_{i-1})
\cdot
(s_{i+1}-s_i)
}{
\|s_i-s_{i-1}\|_2
\|s_{i+1}-s_i\|_2
}
\right).
\]
Lower smoothness values indicate smoother paths with smaller directional changes.
\subsection{Closed-loop Navigation Metric Definitions}

For closed-loop navigation evaluation in simulation, we report Success Rate, Success weighted by normalized inverse Path Length (SPL), and Risk Score.

\paragraph{Success Rate:}
An episode is considered successful if the robot reaches the target goal within a Euclidean distance threshold of (0.5 $\mathrm{m}$) without collision. The success rate is computed as $(\mathrm{SR}=\frac{1}{M}\sum_{i=1}^{M}S_i), where (S_i \in {0,1})$ indicates whether episode $(i)$ is successful and $(M)$ denotes the total number of evaluation episodes.

\paragraph{Success weighted by normalized inverse Path Length (SPL):}
\paragraph{Success Weighted by Path Length (SPL):}
We evaluate closed-loop navigation efficiency using two complementary metrics: standard SPL and conditional SPL. Standard SPL considers all evaluation episodes, assigning zero contribution to unsuccessful episodes, while conditional SPL measures path efficiency only over successful episodes. They are defined as
\begin{equation}
\mathrm{SPL} =
\frac{1}{N}\sum_{i=1}^{N}
S_i \frac{\ell_i}{\max(p_i,\ell_i)},
\qquad
\mathrm{SPL}_{\mathrm{succ}} =
\frac{1}{N_s}\sum_{i:S_i=1}
\frac{\ell_i}{\max(p_i,\ell_i)},
\end{equation}
where $N$ and $N_s$ denote the total and successful episode
counts, respectively; $S_i \in \{0,1\}$ indicates episode
success; $\ell_i$ is the reference shortest start-to-goal
distance; and $p_i$ is the executed trajectory length.
Standard SPL captures both navigation success and path
efficiency, whereas conditional SPL isolates efficiency
among successful episodes.


\subsection{Conditional SPL Results}

\vgnref{Table}{sspl} reports the conditional SPL for the closed-loop navigation comparisons in \vgnref{Table}{tab:sim_nav}. These results complement standard SPL by measuring path efficiency exclusively over successful navigation episodes.

\begin{table*}[h]
\centering
\caption{Conditional SPL for the closed-loop navigation comparisons in \vgnref{Table}{tab:sim_nav}. Values in brackets denote approximate 95\% confidence intervals.}
\label{sspl}
\small
\setlength{\tabcolsep}{6pt}
\begin{tabular}{llcc}
\toprule
Evaluation Protocol & Method & Forest $\mathrm{SPL}_{\mathrm{succ}}\uparrow$ & City $\mathrm{SPL}_{\mathrm{succ}}\uparrow$ \\
\midrule
\multirow{7}{*}{Complete Navigation Stack}
 & iPlanner & \textbf{0.999 [0.997, 1.000]} & \textbf{0.999 [0.996, 1.000]} \\
 & ViPlanner & \underline{0.993 [0.989, 0.997]} & \textbf{0.999 [0.998, 1.000]} \\
 & POVNav & 0.846 [0.813, 0.879] & 0.826 [0.768, 0.884] \\
 & VGN$^1$  & 0.853 [0.824, 0.882] & 0.969 [0.953, 0.986] \\
 & VGN$^2$  & 0.818 [0.786, 0.850] & 0.922 [0.885, 0.959] \\
 & VGN$^3$  & 0.853 [0.818, 0.888] & 0.957 [0.932, 0.981] \\
 & VGN$^4$  & 0.924 [0.904, 0.944] & \underline{0.989 [0.979, 0.998]} \\
\midrule
\multirow{5}{*}{\shortstack[l]{Traversability Estimator\\+ Fixed Navigation Module}}
 & WVN & 0.977 [0.895, 1.000] & 0.961 [0.933, 0.989] \\
 & W-RIZZ & 0.986 [0.978, 0.994] & 0.989 [0.973, 1.000] \\
 & CHUNGUS & \textbf{0.996 [0.992, 0.999]} & 0.979 [0.953, 1.000] \\
 & VGN (RUGD) & \textbf{0.996 [0.994, 0.999]} & 0.\textbf{996 [0.992, 1.000]} \\
 & VGN (Cityscapes) & \underline{0.995 [0.992, 0.998]} & \underline{0.992 [0.983, 1.000]} \\
\bottomrule
\end{tabular}
\vspace{2pt}
\begin{minipage}{\textwidth}
\footnotesize
\textit{Note:}
VGN$^1$: CTG-augmented graph search;
VGN$^2$: CTG augmented graph-search w/o heuristic;
VGN$^3$: direct gradient;
VGN$^4$: gradient-based sampling.
\end{minipage}
\end{table*}

\section{ Navigation Demonstration} \label {nd}
We additionally provide several real-world deployment examples across
different indoor and outdoor navigation scenarios. The demonstrated
environments include narrow trails, mixed pavement--grass terrain,
park-like scenes with trees and benches, paved pathways, cluttered
outdoor areas, and indoor corridors. Across these deployments, the
monocular RGB observation is used to predict dense traversability and
goal-conditioned cost-to-go representations for local image-space
planning, while global goal projection and goal monitoring rely on an
external localization system. The examples further demonstrate the
practical deployment of VGN across diverse scene layouts, terrain types,
obstacle configurations, and illumination conditions.
   
\begin{sidewaysfigure}[p]
    \centering
    \includegraphics[width=0.95\textheight]{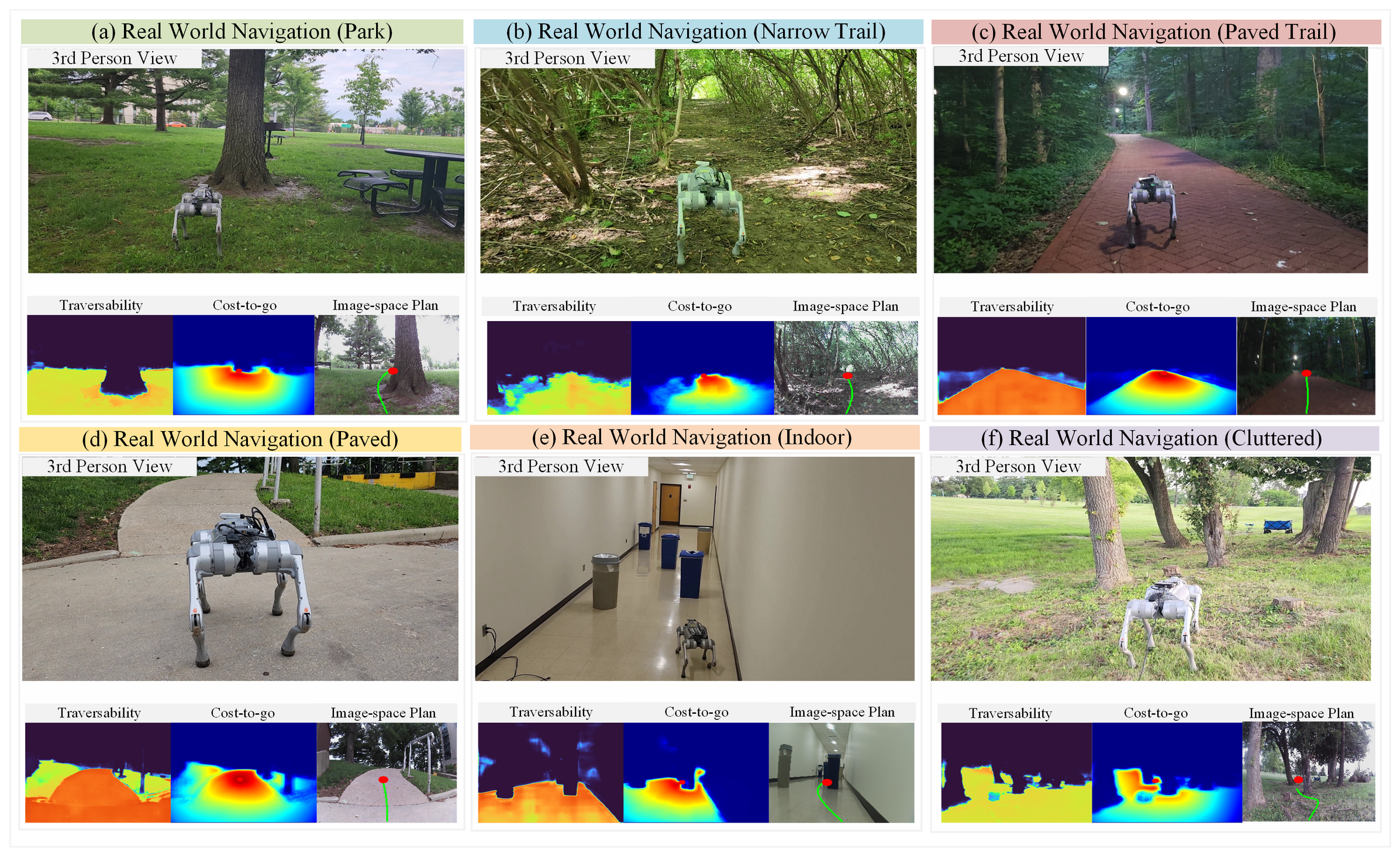}
    \caption{Real-world closed-loop deployment.}
    \label{rd}
\end{sidewaysfigure}

\end{document}